\documentclass[10pt,twocolumn,letterpaper]{article}
\usepackage[T1]{fontenc}
\usepackage{times}
\usepackage{amsmath,amssymb,booktabs,graphicx,array,multirow,xcolor}
\usepackage[numbers,sort&compress]{natbib}
\usepackage{caption,placeins,enumitem,algorithm}
\usepackage[noend]{algpseudocode}
\usepackage[hyphens]{url}
\definecolor{linkink}{RGB}{36,78,111}
\usepackage[breaklinks,colorlinks,allcolors=linkink]{hyperref}
\newcommand{\accel}{\mathcal{A}}

\makeatletter
\renewcommand{\section}{\@startsection{section}{1}{0pt}%
  {-11pt plus -2pt minus -2pt}{6pt}{\large\bfseries}}
\renewcommand{\subsection}{\@startsection{subsection}{2}{0pt}%
  {-9pt plus -2pt minus -1pt}{5pt}{\normalsize\bfseries}}
\makeatother
\renewenvironment{abstract}
  {\par{\centering\large\bfseries Abstract\par}\nobreak\vspace{6pt}\noindent}
  {\par}
\newcommand{\papertitle}{Same Policy, Better View: Uncertainty-Guided Viewpoint Search for Manipulation Recovery}
\newcommand{\authornames}{Junyu Long, Weiyu Guo, Ziyang Rao, Yiren Zhao, Guoying Sun, Chenyang Jiang, Jianyu Chen, Yandong Guo, Jingyong Su}
\newcommand{\authorblock}{%
  {\large
    Junyu Long$^{1}$\quad Weiyu Guo$^{2}$\quad Ziyang Rao$^{3}$\quad
    Yiren Zhao$^{3}$\quad Guoying Sun$^{1}$\\[3pt]
    Chenyang Jiang$^{1}$\quad Jianyu Chen$^{1}$\quad
    Yandong Guo$^{4}$\quad Jingyong Su$^{1}$\par}
  \vspace{7pt}
  {\normalsize
    $^{1}$Harbin Institute of Technology, Shenzhen\qquad
    $^{2}$The Hong Kong University of Science and Technology\\[2pt]
    $^{3}$The Hong Kong University of Science and Technology (Guangzhou)\qquad
    $^{4}$AI$^{2}$ Robotics\par}}
\newcommand{\shiftcaption}{\textbf{Original benchmarks and head-view perturbations.}
Orig.$^{*}$ reports published success (\%) on LIBERO (OpenPI~\cite{openpilibero}, FluxVLA~\cite{fluxweights}, RLDX-1~\cite{rldx1}, in row order) and GR1 (FluxVLA~\cite{fluxvla} for the first two rows, RLDX-1~\cite{rldx1} for the third). HVP gives our fixed-view measurements at perturbed starts with the indicated backbones. Gap is HVP minus Orig. in percentage points across protocols. $^{\dagger}$ marks FluxVLA weights.}
\newcommand{\recoverycaption}{\textbf{Recovery from perturbed starts.}
Our task-weighted success rates (\%). $^{\dagger}$ marks FluxVLA weights~\cite{fluxweights,fluxvla}. UGVS reports mean$\pm$SD over three search seeds sharing the same Stay trials. $\Delta$ is the gain over Stay (pp) and $\bar Q$ the mean query count.}
\hypersetup{pdftitle={\papertitle},pdfauthor={\authornames},
  pdfkeywords={Active Perception, Vision-Language-Action Models, Viewpoint Robustness}}

\begin{document}
\flushbottom
\twocolumn[{%
  \centering
  {\fontsize{18}{21}\selectfont\bfseries
    Same Policy, Better View: Uncertainty-Guided\\
    Viewpoint Search for Manipulation Recovery\par}
  \vspace{11pt}
  \authorblock
  \vspace{12pt}
}]
\begin{abstract}
Given a familiar task in an unfamiliar view, humans typically seek a better viewpoint before acting, moving the head until the scene looks familiar or occluded regions become visible. Robot policies, in contrast, act on whatever the camera provides. Rotating the head camera shifts the input distribution of a vision-language-action (VLA) policy. In matched LIBERO evaluations, success across three backbones falls from 94--97\% at the reference view to 38--67\% at perturbed views. We propose Uncertainty-Guided Viewpoint Search (UGVS), which lets a robot with a movable head search for a view that a frozen policy already handles well. The challenge is that such views are unlabeled, and judging them by task success requires costly closed-loop rollouts. UGVS instead uses denoising acceleration (Accel) along the policy's flow-matching trajectory as an uncertainty signal before execution. This signal is informative on average but noisy at individual views, and in our comparisons local score-guided search underperforms random sampling. Through camera exploration, UGVS learns continuous head movements from past observations, poses, and scores. A scale-calibrated reward credits reductions in the lowest observed Accel and penalizes additional queries. The unchanged policy then acts from the selected view. Compared with direct execution from perturbed views, UGVS improves manipulation success rates across three backbones by 13.76 to 44.08 percentage points on LIBERO-HVP and by 4.98 to 17.36 percentage points on GR1-HVP, the two head-view perturbation benchmarks we construct. Mean success on four real-robot tasks rises from 20\% to 35\%.
\end{abstract}

\section{Introduction}
A change in viewpoint alone can cause a robot to fail at a task it would otherwise complete. For vision-language-action (VLA) policies~\cite{rt2,openvla,pi05}, rotating a head camera shifts the visual input distribution even when the scene and instruction remain unchanged~\cite{liberoplus}. We measure this effect on LIBERO by varying the initial camera orientation. Across 40 tasks, success drops from 95.13\% to 62.55\% for $\pi_{0.5}$ and from 94.25\% to 38.11\% for GR00T N1.5 under the same perturbations (Appendix~\ref{app:final}).

Existing approaches improve robustness across viewpoints~\cite{rvt,crossviewflow,anycamvla}, learn camera and manipulation actions jointly~\cite{sapave}, or fine-tune a VLA on view-aligned demonstrations~\cite{activealign}. A robot with an active head camera can adapt the viewpoint to the frozen policy. Even if the policy fails from its current view, it may already know how to complete the task from another. When the original camera pose is unknown or the mount has shifted, how can the robot identify such a view before attempting the task?

Sea$^2$ learns camera control from frozen perception models~\cite{sea2}. For manipulation, the action generator itself offers feedback before the arm moves. A flow-matching VLA generates an action chunk by integrating a velocity field. Denoising acceleration (Accel) measures how abruptly the velocity changes along this trajectory and has been used to detect failures~\cite{rao2026accel}. We use Accel to compare views before the robot acts.

The difficulty is ranking views of a particular scene. For $\pi_{0.5}$, negative Accel correlates strongly with success across orientation averages (Spearman $\rho=0.945$), yet the median within-state correlation is 0.439 (Fig.~\ref{fig:response}). On both benchmarks, searching locally around the lowest score yields lower success than independent random search for all three backbones (Table~\ref{tab:acquisition_controls}).

We propose \textbf{Uncertainty-Guided Viewpoint Search (UGVS)} (Fig.~\ref{fig:overview}). The searcher compares past observations, relative poses, and scores to decide where to move and when to stop within a query budget. Training rewards reductions in the lowest observed Accel and charges for each additional query. This lets the searcher explore other directions without losing a promising candidate. The robot then returns to the view with the lowest Accel and holds its head fixed throughout manipulation.

UGVS improves manipulation success across all three backbones on both LIBERO-HVP and GR1-HVP (Table~\ref{tab:main}). On four physical robot tasks, mean success rises from 20\% to 35\%. On eight LIBERO-HVP tasks with $\pi_{0.5}$, withholding past scores from the searcher lowers success from 81.25\% to 66.67\% even though the reward and final selection rule still use Accel (Table~\ref{tab:components}). Across two nonzero mounting offsets, UGVS also outperforms mechanical homing and a fixed coverage scan (Table~\ref{tab:mount_main}).

\noindent We make three contributions.\nopagebreak[4]
\begin{itemize}[topsep=2pt,itemsep=2pt,parsep=0pt,partopsep=0pt]
\item We show that a \textbf{frozen VLA} can guide viewpoint search through its own action uncertainty, without target-view demonstrations or task-success rewards.
\item We propose \textbf{UGVS}, a history-conditioned search policy for continuous head motion. Its scale-calibrated reward balances score improvements against query costs.
\item We construct \textbf{LIBERO-HVP and GR1-HVP} from existing tasks~\cite{libero,gr1tasks,grootn1}. Paired trials at perturbed head poses measure both recoveries and new failures.
\end{itemize}
\section{Related Work}

\noindent\textbf{Viewpoint robustness and evaluation.}
Vision-language-action policies combine language-conditioned control~\cite{saycan,palme,voxposer,rt2,openvla} with diffusion or flow-based action generation~\cite{diffusionpolicy,flowmatching,pi05,groot15,rldx1}. RVT renders virtual views~\cite{rvt}, Vantage selects views for fine-tuning~\cite{vantage}, and Cross-View Action Consistency trains consistent action flows across views~\cite{crossviewflow}. AnyCamVLA synthesizes observations in the training camera frame for a frozen policy~\cite{anycamvla}. Its LIBERO setup trains a view synthesis model with rendered multiview data. LIBERO-Plus measures robustness under visual perturbations~\cite{liberoplus}. HVP adds paired trials from the same perturbed start to measure what camera search recovers and which failures it introduces.

\smallskip
\noindent\textbf{Active perception for manipulation.}
Active perception uses information gain and observation history to decide what to observe~\cite{bajcsy1988,aloimonos1988,active2018,activeinfo,mnih2014,jayaraman2016,jayaraman2018,apple}. Visual servoing and Multi-View Picking use feedback during motion~\cite{visualservo,mvp}, while ActiveVLA uses 3D zoom~\cite{activevla}. SaPaVe learns camera and manipulation actions jointly and evaluates them on ActiveManip-Bench~\cite{sapave}. ActiveAlign collects view-aligned demonstrations for fine-tuning~\cite{activealign}, See2Act refines viewpoints during denoising~\cite{see2act}, and SOMA builds a spatial memory from head scans and retrieves it during execution~\cite{soma}. UGVS acquires a view before manipulation and then hands control to the frozen policy.

\smallskip
\noindent\textbf{Feedback from frozen models.}
Sea$^2$ trains camera control from frozen perception feedback under domain shift~\cite{sea2,clipdomainsurvey,openxpert}. General uncertainty methods include dropout, learned uncertainty, and ensembles~\cite{mcdropout,uncertaintytypes,ensembles}. For action generation, Diff-DAgger uses diffusion loss to trigger intervention~\cite{diffdagger}, and Accel uses velocity changes in flow trajectories to detect failures~\cite{rao2026accel}. UGVS uses Accel to reward camera moves that improve the best observed score and to guide which views a searcher visits before manipulation.
\section{Method}
\begin{figure*}[!t]
\centering\includegraphics[width=\textwidth]{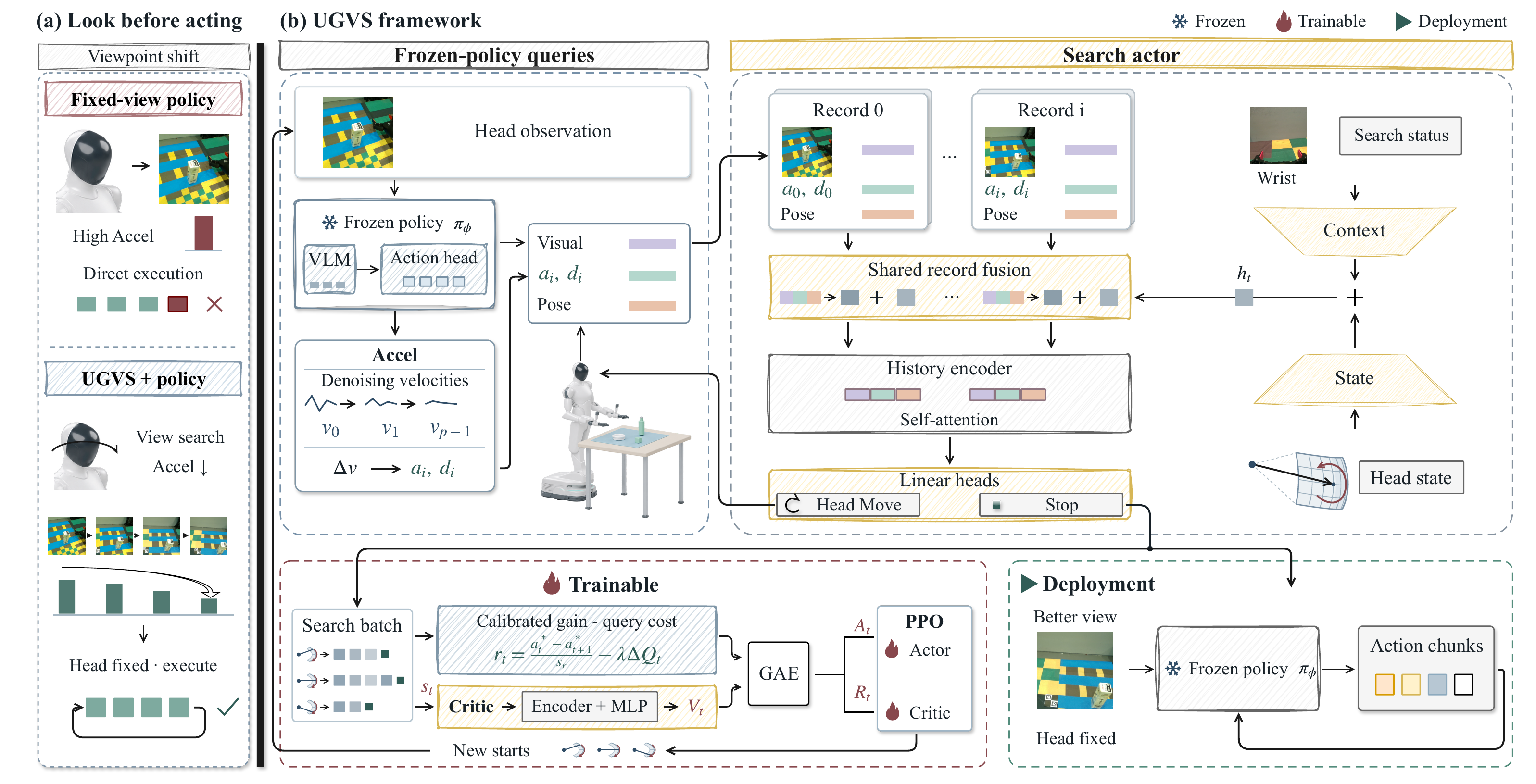}
\caption{\textbf{UGVS: look before acting.} (a) Initial viewpoint search improves the observation supplied to a frozen manipulation policy. (b) Policy queries yield visual features and Accel feedback; the search actor combines their history with camera state and query context to predict continuous camera motion or stopping. Training uses search rewards and a critic to update the searcher through GAE/PPO. Deployment selects the best visited view and enters the original manipulation loop with the head fixed. Camera views show a real handover. Scores, poses, and outcomes are schematic.}
\label{fig:overview}
\end{figure*}

UGVS acquires a camera view before the frozen policy manipulates (Fig.~\ref{fig:overview}).

\subsection{Problem Formulation}
\label{sec:phase}
A pretrained VLA policy $\pi_\phi$ maps camera observations, robot state, and an instruction $\ell$ to action chunks. Given a scene and instruction, the goal is to find a view from which the frozen policy is most likely to succeed within a budget of $Q$ queries. Search starts from the current view, including when remounting or calibration drift leaves the training reference pose unknown. If that pose is known and reachable, the camera can return to it directly (Sec.~\ref{sec:design}). Search-policy updates use the Accel score as a proxy for manipulation success.

Let $c=(c^{\rm yaw},c^{\rm pitch})\in\mathcal C$ denote the camera control state in a bounded domain. In the acquisition phase, UGVS chooses either a continuous increment to $c$ or a stop decision under a query budget $Q$. A separate camera interface applies the increment. Each query records the resulting observation, pose, and feedback from $\pi_\phi$, with the scene and manipulation configuration held fixed. HVP fixes the starting orientation from a catalogue; subsequent increments may reach legal views outside it. Search ends by selecting one acquired view. In the execution phase, the camera controller holds that setting and $\pi_\phi$ resumes closed-loop manipulation. Search-policy rollouts use camera observations and frozen-model scores as feedback.

\subsection{UGVS Framework}
\label{sec:network}
Figure~\ref{fig:overview} shows how policy queries and search decisions form a feedback loop. Each camera movement adds a visual--geometric record to the history. The search actor interprets these records in the current decision context to choose the next movement or stop. Retaining the best observed view allows acquisition to explore beyond its current best candidate.

\noindent\textbf{Frozen-policy feedback.}\label{sec:score} We use denoising acceleration (Accel)~\cite{rao2026accel}, which measures relative changes in flow velocity along the VLA's action-generation trajectory. At each view, two shared scoring-noise samples give the mean $a_i$ and standard deviation $d_i$. Reusing these samples across views controls noise variation in their comparison. A query also provides native visual features $z_i$ and camera pose $g_i$ relative to the initial view. Together with visit-order, current-view, and best-view flags $b_i$, they form one record in history $H_t$. Accel computation and model-specific feature interfaces are specified in Appendix~\ref{app:implementation}.

\smallskip
\noindent\textbf{Decision-conditioned history.} The same record can call for different moves as the search unfolds. A new view may be worth trying early on, while one remaining query may be better spent returning to the best view. We add the same context $h_t$ to each projected record. One encoder reads search status $u_t$ and any auxiliary observation. Another reads the head state $j_t$, including its angles and remaining motion margins. Their sum gives $h_t$.

Self-attention~\cite{transformer} lets the searcher compare visited records. Masked mean pooling summarizes these records for two linear heads that predict the stop probability and the mean yaw--pitch step. The motion transform maps that step into the interval allowed by the current head pose, the overall camera range, and the per-step motion limits. Backbone-specific feature adapters feed the same search architecture (Appendix~\ref{app:implementation}).

\subsection{Training through Camera Exploration}
\label{sec:training}
\noindent\textbf{Rewarding improvements to the best view.} Training episodes start from perturbed camera configurations across training tasks and scenes. The actor samples camera movements and stopping decisions, querying the frozen manipulation model at each acquired view. Generated manipulation actions are discarded. Thus camera exploration supplies both experience and supervision, without target-view demonstrations, manipulation rollouts, or task-success rewards. Checkpoint selection is described separately in Sec.~\ref{sec:setup}. We reward improvement in the lowest observed mean Accel, $a_t^*$, and charge a penalty $\lambda$ for every additional query (Sec.~\ref{sec:sensitivity}):
\begin{equation}
r_t=\frac{a_t^*-a_{t+1}^*}{s_r}-\lambda\Delta Q_t.
\label{eq:reward}
\end{equation}
Here $\Delta Q_t$ counts newly charged queries, including verification on return to the best view. The reward credits a view only when it improves the candidate available for eventual execution; visiting a worse view preserves that candidate and incurs the query cost. The scale $s_r$ is the cumulative median of mandatory initial-query scores collected during training. It is updated after complete batches and held fixed during reward calculation and optimization, keeping improvement and acquisition cost comparable as training proceeds. With no discounting, accumulated improvement is the initial-to-final reduction in the best score. Appendix~\ref{app:proxy_bound} relates this objective to manipulation risk under a local score--risk alignment assumption.

\begin{algorithm}[!t]

\caption{{UGVS: search, training, and deployment}}
\label{alg:search}
\small
\begin{algorithmic}[1]
\Require {Frozen model} $\pi_\phi$, {search actor} $\pi_\theta$, {critic} $V_\psi$, {budget} $Q$
\Ensure {Trained search actor, or manipulation from the selected view}
\Statex \textbf{{Shared search}} $\operatorname{Search}(c_0,m)$
\State {Fix objects and arm; keep $\pi_\phi$ frozen.}
\State {Query visual features, pose, and Accel feedback at $c_0$.}
\State {Initialize $H$ and $\tau$; $q\gets1$, $c,\hat c\gets c_0$.}
\While{$q<Q-1$}
  \State $s_t\gets(H,u_t,j_t)$
  \State {Sample or deterministically select $\alpha_t\gets\pi_\theta(s_t;m)$.}
  \If{$\alpha_t\ne\textsc{Stop}$}
    \State {Move the camera: $c\gets c+\Delta c_t$, within its bounds.}
    \State {Query $c$; append its record to $H$; $q\gets q+1$.}
  \EndIf
  \If{$\alpha_t=\textsc{Stop}$ \textbf{or} $q=Q-1$}
    \State $\hat c\gets\operatorname{BestView}(H)$
    \State {If needed, return to $\hat c$, verify, and charge one query.}
  \EndIf
  \State {Append the transition and $a_t^*,a_{t+1}^*,\Delta Q_t$ to $\tau$.}
  \State {Break if terminal.}
\EndWhile
\State \Return {selected view $\hat c$ and search trajectory $\tau$}
\Statex \textbf{{Training: repeat for complete batches}}
\State {Collect $\operatorname{Search}(c_0,\mathrm{sample})$ from perturbed initial states.}
\State {Set $s_r$ to the cumulative median of initial scores $a_0$.}
\State {Hold $s_r$ fixed; compute rewards $r_t$ using Eq.~\ref{eq:reward}.}
\State $(A_t,R_t)\gets\operatorname{GAE}(r_t,V_\psi(s_t))$, $V_\psi(s_T)=0$
\State {Update actor parameters $\theta$ by PPO using advantages $A_t$.}
\State {Update critic parameters $\psi$ by regressing $V_\psi$ to $R_t$.}
\Statex \textbf{{Deployment: one initial search}}
\State $(\hat c,\tau)\gets\operatorname{Search}(c_0,\mathrm{deterministic})$
\State {Hold $\hat c$; loop: observe, generate and execute $\pi_\phi$ chunks.}
\end{algorithmic}
\end{algorithm}

\smallskip
\noindent\textbf{Actor and critic updates.} A separate critic encodes the same search observations with independent weights and predicts the remaining cumulative search reward through an MLP value head. Complete search episodes, including the terminal reward and any return-query cost, form an optimization batch. Generalized advantage estimation (GAE)~\cite{gae} combines observed rewards with critic values to estimate advantages. Proximal policy optimization (PPO)~\cite{ppo} updates the actor using those advantages. The critic learns to predict the corresponding return targets $R_t$ (Algorithm~\ref{alg:search}). After an update, new perturbed starts provide the next batch. The manipulation model remains frozen throughout. Model widths, sampling details, optimization settings, and checkpoint selection are given in Appendices~\ref{app:implementation}--\ref{app:lineage}.

\subsection{Deployment with One Initial Search}
\label{sec:termination}
At deployment, UGVS scores the starting observation and iterates the same query--decision loop with deterministic actor outputs. A stop probability of at least $0.5$ ends acquisition; otherwise, the predicted motion mean is mapped to the valid angle increment. Search also terminates when the remaining budget must be reserved for a possible return query.

The selected view is the visited configuration with the lowest mean Accel, with ties resolved in favor of the earlier record. If necessary, the head returns to that view and verifies the observation. Budget $Q$ includes initial scoring, acquired views, and return verification. The head then stays fixed while the original manipulation policy repeatedly observes the evolving scene, generates action chunks, and executes them. Search runs once at the initial state; the critic is used only during training. Algorithm~\ref{alg:search} gives the shared search loop and the two execution modes.

\begin{figure}[!t]
\centering\includegraphics[width=.96\linewidth,trim=0 0 0 2bp,clip]{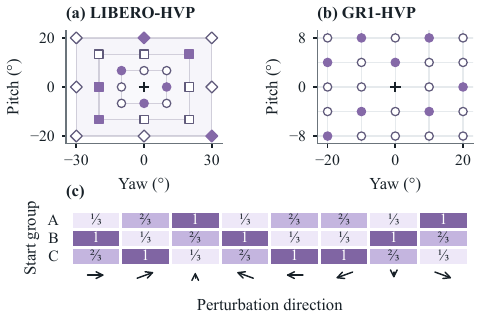}
\caption{\textbf{HVP construction.} (a) LIBERO-HVP uses three amplitudes in eight directions. (b) GR1-HVP uses a yaw--pitch grid. Each catalogue has 24 starts, with group A filled and the reference marked $+$. (c) LIBERO-HVP direction--amplitude assignments.}
\label{fig:camera_protocol}
\end{figure}

\begin{figure*}[!t]
\centering\includegraphics[width=\textwidth]{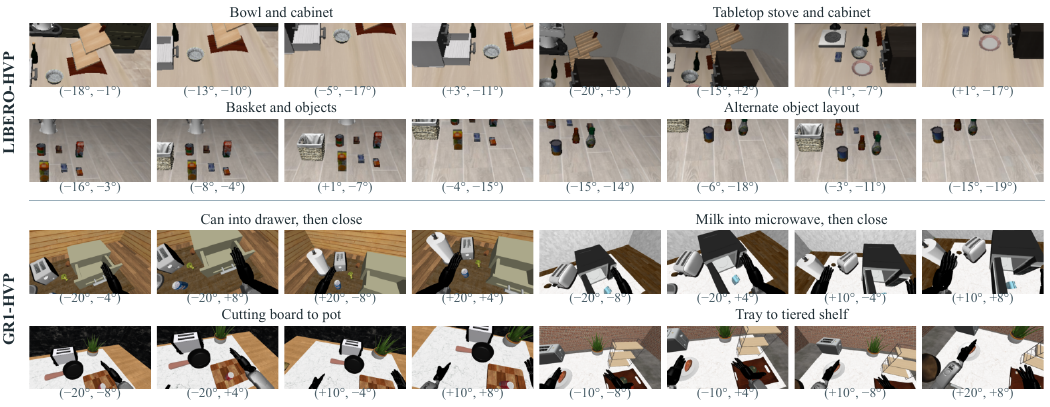}
\caption{\textbf{Examples from the HVP benchmarks.} Within each group, the scene and manipulation state are fixed. LIBERO-HVP uses a third-person camera as a virtual head camera, rotating it about its optical center. Both benchmarks label angles as (yaw, pitch). GR1-HVP perturbs simulated head joints, changing camera position and orientation through forward kinematics. The GR1 pairs report the nominal head-joint targets selected from the benchmark catalogue of perturbed starts.}
\label{fig:hvp_examples}
\end{figure*}

\subsection{Head-View Perturbation Benchmarks}
\label{sec:perturbation}
\noindent\textbf{Shared protocol.} Head-View Perturbation (HVP) adds a camera-control interface to existing manipulation tasks. For each paired trial, we keep the original instruction, object and robot initial state, and success criterion. We set a perturbed camera start and compare direct execution there with search from the same start. UGVS sends bounded yaw--pitch increments to the camera interface while the frozen manipulation policy supplies feedback. The camera commands run through the benchmark controller, separate from the manipulation action channels. Both benchmarks use a $10^\circ$ per-axis step limit and a catalogue of 24 perturbed starts plus a separate reference. Each initial state receives one of three groups of eight starts, with assignments rotating across states (Fig.~\ref{fig:camera_protocol}). Figure~\ref{fig:hvp_examples} shows how head perturbations change the observed workspace before manipulation.

\smallskip
\noindent\textbf{LIBERO-HVP.} We use the 40 core LIBERO tasks~\cite{libero}, which have no articulated head camera. We use its external third-person \texttt{agentview} as a virtual head camera. The simulator updates its extrinsic rotation about the existing optical center according to the searcher's yaw--pitch commands. The wrist camera and manipulation action interface remain in their original configuration. We construct the start catalogue from eight directions at three amplitudes within $\pm30^\circ$ yaw and $\pm20^\circ$ pitch.

\smallskip
\noindent\textbf{GR1-HVP.} We extend all 24 RoboCasa GR-1 Tabletop Tasks~\cite{gr1tasks,grootn1} on the Fourier GR-1 humanoid in RoboCasa~\cite{robocasa}. The interface sends the searcher's commands to the simulated head joints. Forward kinematics change both the position and orientation of the camera, with a zero roll target. The frozen manipulation policy retains its arm, hand, and waist control. The start catalogue uses a yaw--pitch grid within $\pm20^\circ$ yaw and $\pm8^\circ$ pitch. After search, the controller holds the chosen head joint target during manipulation. Appendix~\ref{app:perturbation} specifies the two catalogues and their weighting.

\begin{table}[!b]
\centering\small\setlength{\tabcolsep}{2pt}
\caption{\shiftcaption}
\label{tab:hvp_shift}
\newcommand{\hvpvalue}[2]{#1\makebox[0.67em][l]{\ensuremath{{}^{#2}}}}
\begin{tabular*}{\columnwidth}{@{}l@{\extracolsep{\fill}}rrrrrr@{}}
\toprule
& \multicolumn{3}{c}{LIBERO} & \multicolumn{3}{c}{GR1}\\
\cmidrule(lr){2-4}\cmidrule(l){5-7}
{Backbone} & {Orig.$^{*}$} & HVP & {Gap} & {Orig.$^{*}$} & HVP & {Gap}\\
\midrule
$\pi_{0.5}$~\cite{pi05} & 96.85 & \hvpvalue{62.55}{} & $-34.30$ & 51.42 & \hvpvalue{26.74}{\dagger} & $-24.68$\\
GR00T N1.5~\cite{groot15} & 93.95 & \hvpvalue{38.11}{\dagger} & $-55.84$ & 44.30 & \hvpvalue{6.60}{\dagger} & $-37.70$\\
RLDX-1~\cite{rldx1} & 97.80 & \hvpvalue{66.92}{} & $-30.88$ & 58.70 & \hvpvalue{7.99}{} & $-50.71$\\
\bottomrule
\end{tabular*}
\end{table}

\noindent\textbf{Viewpoint sensitivity of frozen policies.} All three backbones exceed 93\% on original LIBERO, while direct execution under HVP ranges from 38.11\% to 66.92\% (Table~\ref{tab:hvp_shift}). On GR1, RLDX leads in the published evaluations and $\pi_{0.5}$ leads at perturbed starts. The gaps summarize results across protocols. HVP estimates recovery by pairing direct execution and search at the same start.
\begin{table*}[!t]
\centering\small\setlength{\tabcolsep}{3.5pt}\renewcommand{\arraystretch}{1}
\caption{\recoverycaption}
\label{tab:main}
\begin{tabular*}{\textwidth}{@{}l@{\hspace{4pt}\extracolsep{\fill}}rrrrrrr@{}}
\toprule
\multicolumn{8}{@{}l}{\textbf{{Fixed View (Stay)}}}\\
\midrule[.45pt]
\textit{LIBERO-HVP} & Spatial & Object & Goal & LIBERO-10 & \textbf{All 40} & $\Delta$ & $\bar Q$\\
\midrule
$\pi_{0.5}$~\cite{pi05} & 68.00 & 74.25 & 60.81 & 47.13 & 62.55 & \textemdash & 0.00\\
GR00T N1.5\textsuperscript{$\dagger$}~\cite{groot15} & 29.25 & 34.75 & 58.63 & 29.81 & 38.11 & \textemdash & 0.00\\
RLDX-1~\cite{rldx1} & 72.69 & 79.19 & 68.38 & 47.44 & 66.92 & \textemdash & 0.00\\
\midrule[.45pt]
\textit{GR1-HVP} & \multicolumn{2}{r}{{Rearrangement (18)}} & \multicolumn{2}{r}{{Place \& Close (6)}} & \textbf{All 24} & $\Delta$ & $\bar Q$\\
\midrule
$\pi_{0.5}$\textsuperscript{$\dagger$}~\cite{pi05} & \multicolumn{2}{r}{26.85} & \multicolumn{2}{r}{26.39} & 26.74 & \textemdash & 0.00\\
GR00T N1.5\textsuperscript{$\dagger$}~\cite{groot15} & \multicolumn{2}{r}{7.87} & \multicolumn{2}{r}{2.78} & 6.60 & \textemdash & 0.00\\
RLDX-1~\cite{rldx1} & \multicolumn{2}{r}{7.41} & \multicolumn{2}{r}{9.72} & 7.99 & \textemdash & 0.00\\
\midrule[.85pt]
\multicolumn{8}{@{}l}{\textbf{{Execute after View Search}}}\\
\midrule[.45pt]
\textit{LIBERO-HVP} & Spatial & Object & Goal & LIBERO-10 & \textbf{All 40} & $\Delta$ & $\bar Q$\\
\midrule
$\pi_{0.5}$ $+$ UGVS (Ours) & $90.50\!\pm\!2.26$ & $95.75\!\pm\!2.61$ & $85.67\!\pm\!3.80$ & $77.71\!\pm\!1.60$ & $\mathbf{87.41}\!\pm\!2.38$ & \textbf{+24.86} & 6.76\\
GR00T N1.5\textsuperscript{$\dagger$} $+$ UGVS (Ours) & $79.42\!\pm\!5.50$ & $86.25\!\pm\!2.40$ & $87.10\!\pm\!2.80$ & $76.00\!\pm\!2.88$ & $\mathbf{82.19}\!\pm\!1.28$ & \textbf{+44.08} & 7.81\\
RLDX-1 $+$ UGVS (Ours) & $89.19\!\pm\!1.57$ & $85.96\!\pm\!3.56$ & $79.90\!\pm\!2.19$ & $67.69\!\pm\!6.19$ & $\mathbf{80.68}\!\pm\!2.49$ & \textbf{+13.76} & 4.86\\
\midrule[.45pt]
\textit{GR1-HVP} & \multicolumn{2}{r}{{Rearrangement (18)}} & \multicolumn{2}{r}{{Place \& Close (6)}} & \textbf{All 24} & $\Delta$ & $\bar Q$\\
\midrule
$\pi_{0.5}$\textsuperscript{$\dagger$} $+$ UGVS (Ours) & \multicolumn{2}{r}{$39.51\!\pm\!2.76$} & \multicolumn{2}{r}{$25.23\!\pm\!2.81$} & $\mathbf{35.94}\!\pm\!2.56$ & \textbf{+9.20} & 5.83\\
GR00T N1.5\textsuperscript{$\dagger$} $+$ UGVS (Ours) & \multicolumn{2}{r}{$13.35\!\pm\!1.14$} & \multicolumn{2}{r}{$6.25\!\pm\!3.18$} & $\mathbf{11.57}\!\pm\!1.52$ & \textbf{+4.98} & 7.88\\
RLDX-1 $+$ UGVS (Ours) & \multicolumn{2}{r}{$28.24\!\pm\!6.30$} & \multicolumn{2}{r}{$16.67\!\pm\!1.84$} & $\mathbf{25.35}\!\pm\!4.43$ & \textbf{+17.36} & 7.89\\
\bottomrule
\end{tabular*}
\end{table*}

\section{Experiments}
\label{sec:experiments}
Our first question is how much manipulation a frozen policy recovers when the robot can adjust its view. We compare direct execution and search from paired starts on two benchmarks and four physical-robot tasks. The simulation benchmarks cover both rotation about a fixed optical center and motion through articulated head joints. Comparing against a matched reference view also quantifies how much of the loss due to perturbation the search recovers.

Our second question is which search decisions account for the recovery. We compare learned and heuristic acquisition under a shared cap and selection rule, then test what happens when the actor cannot read the scores and when mechanical zero shifts away from a known useful view. We vary the query penalty and cap to measure search cost.

\subsection{Experimental Setup}
\label{sec:setup}

\noindent\textbf{Tasks and trial conditions.} LIBERO-HVP evaluates 40 tasks with ten initial states each, eight starts per state, and two executions per start. GR1-HVP uses 576 paired starts across 24 tasks, with three initial states and eight starts per state covering all 24 perturbations per task (Sec.~\ref{sec:perturbation}). The LIBERO-HVP aggregate includes cases used for checkpoint selection.

\smallskip
\noindent\textbf{Policies and checkpoint selection.} On each benchmark we train separate searchers for $\pi_{0.5}$~\cite{pi05}, GR00T N1.5~\cite{groot15}, and RLDX-1~\cite{rldx1}. For GR1-HVP, $\pi_{0.5}$ and GR00T use the public RoboCasa fine-tunes from FluxVLA Engine~\cite{fluxvla}; RLDX uses the released GR-1 Tabletop fine-tune~\cite{rldx1}. GR00T also uses the suite-specific FluxVLA weights on LIBERO (Table~\ref{tab:hvp_shift}). Manipulation success is used to choose checkpoints on a fixed panel. For each LIBERO-HVP backbone we pick a common checkpoint by the mean over three seeds, breaking ties by fewer queries, then earlier training (Appendix~\ref{app:lineage}). Search gradients use only the rewards from camera exploration.

\smallskip
\noindent\textbf{Controls and metrics.} Paired trials share a frozen backbone, scene, starting view, and execution noise. Search arms share limits, scoring and query accounting. We report task-weighted success, paired rescues and harms, and charged queries, with intervals clustered by task (Appendix~\ref{app:metrics}). Stay executes directly from the initial view. The search controls vary how the robot acquires candidates.

\subsection{Manipulation Recovery in Simulation}
\label{sec:simulation}
\noindent\textbf{Search recovers part of the loss at perturbed views.} Relative to matched reference-view success rates of 95.13\%, 94.25\%, and 97.00\%, UGVS closes about 76\%, 79\%, and 46\% of the loss for $\pi_{0.5}$, GR00T, and RLDX, respectively (Table~\ref{tab:main}, Appendix~\ref{app:final}). GR00T more than doubles its success to 82.19\%. RLDX, the strongest perturbed-view backbone, improves with fewer than five queries on average. On the 12 tasks held out from both search training and checkpoint selection, gains are 23.85, 43.80, and 12.69 points (Table~\ref{tab:generalization_libero}).

\noindent Gains span all four suites, with improvements on all 40 tasks for GR00T and RLDX and on 39 for $\pi_{0.5}$. Across backbones, search rescues 18.49--48.13\% of paired trials and introduces failures in 3.08--4.73\%. All three 95\% task-cluster intervals for the overall gain lie above zero (Appendices~\ref{app:final} and~\ref{app:directional_recovery}).

\smallskip
\noindent\textbf{Recovery carries over to an articulated head camera.} On GR1-HVP, RLDX gains most ($+17.36$ points), recovering both rearrangement and place-and-close tasks. $\pi_{0.5}$ improves rearrangement and stays near baseline on place-and-close, while GR00T gains in both groups. All three overall gains have 95\% paired intervals above zero (Appendix~\ref{app:perturbation}). On the eight tasks held out from search training and checkpoint selection, $\pi_{0.5}$ and RLDX gain 11.46 and 21.35 points. GR00T gains 4.69 points with an interval spanning zero (Table~\ref{tab:generalization_gr1}).

\begin{figure*}[!t]
\centering\includegraphics[width=\textwidth]{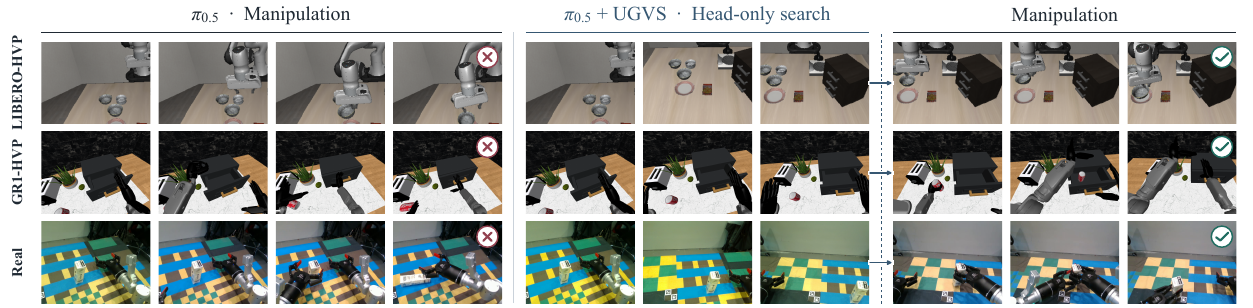}
\caption{\textbf{Viewpoint recovery in simulation and on the robot.} Paired perturbed starts for bowl placement (LIBERO-HVP), can placement and drawer closing (GR1-HVP), and pencil-box handover (Real). The dashed line and arrows mark the transition from head search to manipulation at the selected view. Crosses and check marks denote task failure and success, respectively.}
\label{fig:recovery_cases}
\end{figure*}

\begin{table}[!b]
\centering\small\setlength{\tabcolsep}{1.5pt}
\caption{\textbf{Search strategy comparison.} Success (\%). LIBERO-HVP uses starts completed by every method (1562/1570/1576 by backbone over 40 tasks), while Table~\ref{tab:main} uses the full paired panel. GR1-HVP uses 576 starts per backbone over 24 tasks. UGVS reports mean$\pm$SD over three seeds.}
\label{tab:acquisition_controls}
\begin{tabular*}{\linewidth}{@{\extracolsep{\fill}}lrrr@{}}\toprule
{Acquisition} & $\pi_{0.5}$~\cite{pi05} & GR00T~\cite{groot15} & RLDX-1~\cite{rldx1}\\\midrule
\multicolumn{4}{l}{\textbf{LIBERO-HVP} {(all 40 tasks)}}\\
{Independent random} & 73.88 & 42.99 & 72.02\\
Local-Accel & 66.77 & 39.36 & 68.34\\
UGVS (Ours) & $\mathbf{88.28}\!\pm\!2.34$ & $\mathbf{82.70}\!\pm\!2.00$ & $\mathbf{81.32}\!\pm\!2.06$\\\midrule
\multicolumn{4}{l}{\textbf{GR1-HVP} {(all 24 tasks)}}\\
{Independent random} & 30.73 & 11.11 & 14.24\\
Local-Accel & 29.17 & 9.72 & 11.11\\
UGVS (Ours) & $\mathbf{35.94}\!\pm\!2.56$ & $\mathbf{11.57}\!\pm\!1.52$ & $\mathbf{25.35}\!\pm\!4.43$\\\bottomrule
\end{tabular*}
\end{table}

\smallskip
\noindent\textbf{Learning improves which views are acquired.} Independent random search samples feasible camera moves, and Local-Accel searches near the best view so far. Both share UGVS's eight-query cap and minimum-Accel selection rule, isolating the choice of which views to visit (Table~\ref{tab:acquisition_controls}).

On matched LIBERO-HVP starts, every UGVS seed outperforms both heuristics. Across backbones, the gains over independent random search range from 9.31 to 39.70 percentage points.

On GR1-HVP, UGVS gives the highest mean success for all three backbones. For $\pi_{0.5}$, it improves on independent random search by 5.21 points using 5.83 queries on average versus 7.86. RLDX gains 11.11 points, and both backbones also improve over Local-Accel with 95\% paired intervals above zero. GR00T recovers 4.98 points over Stay and performs close to independent random search (+0.46 points, 95\% paired CI $[-1.97,3.13]$). The additional benefit of learning the acquisition sequence is clearest for $\pi_{0.5}$ and RLDX (Appendix~\ref{app:perturbation}).

\subsection{Real-Robot Manipulation}
\label{sec:real}
\noindent\textbf{Paired starts on the physical robot.} We evaluate frozen $\pi_{0.5}$ on a robot with a movable head camera. For each task, both methods use the same 20 starting targets on a $5\times4$ grid spanning $[-30^\circ,30^\circ]$ yaw and $[-22^\circ,8^\circ]$ pitch. We evaluate barcode scanning, pencil-box handover, three-bowl stacking, and object placement near a pot.

\smallskip
\noindent\textbf{Viewpoint search restores manipulation performance.} UGVS improves all four tasks, raising mean success from 20\% to 35\% (Table~\ref{tab:real}). Across 80 paired starts, it rescues 17 failures and introduces five. A pooled two-sided exact sign test gives $p=0.017$ under independent pairs. Handover has the largest net gain (five successes), and both stacking and placement recover two net successes despite different direct-execution baselines. Figure~\ref{fig:recovery_cases} illustrates the handover: the robot searches for a useful view, holds the head fixed, and completes the task with the original policy.

\begin{table}[!t]
\centering\small\setlength{\tabcolsep}{2.25pt}
\caption{\textbf{Real-robot success (\%).} We test a fine-tuned $\pi_{0.5}$~\cite{pi05} on ten original trials and 20 operator-labeled pairs per task.}
\label{tab:real}
\begin{tabular}{@{}lccccc@{}}
\toprule
{Protocol / method}
 & {Scan}
 & {Handover}
 & \shortstack{{Stack}\\{bowls}}
 & \shortstack{{Place}\\{near pot}}
 & {Mean}\\
\midrule
{Original} $\pi_{0.5}$ & 60 & 60 & 90 & 100 & 77.5\\
\midrule
{Perturbed} $\pi_{0.5}$ & \shortstack{10\\(2/20)} & \shortstack{10\\(2/20)} & \shortstack{25\\(5/20)} & \shortstack{35\\(7/20)} & 20.0\\
\quad $+\,$UGVS ({Ours}) & \textbf{\shortstack{25\\(5/20)}} & \textbf{\shortstack{35\\(7/20)}} & \textbf{\shortstack{35\\(7/20)}} & \textbf{\shortstack{45\\(9/20)}} & \textbf{35.0}\\
\bottomrule
\end{tabular}
\end{table}

\subsection{Mechanisms of Viewpoint Recovery}
\label{sec:analysis}
\label{sec:design}
\label{sec:response}
\noindent\textbf{Controlled analysis.} Component and hyperparameter studies use $\pi_{0.5}$ on a shared eight-task LIBERO-HVP panel, with three seeds and matched training within each comparison. We also use this panel for model selection (Appendix~\ref{app:lineage}). Unless varied, $Q=8$ and $\lambda=0.01$.

\begin{figure}[!t]
\centering\includegraphics[width=\linewidth]{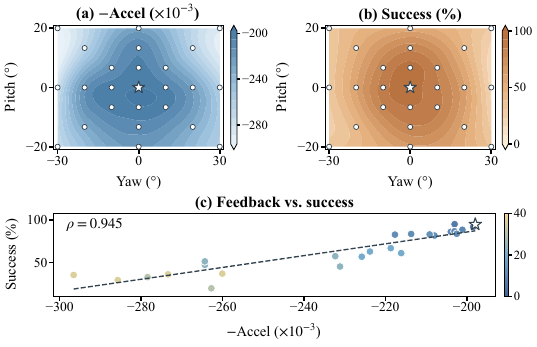}
\caption{\textbf{Viewpoint shift changes feedback and success.} Full ten-step $\pi_{0.5}$ scores. (a,b) Interpolated maps for 24 perturbations and one reference (star), at 800 executions per view. (c) Orientation means colored by angular offset magnitude (degrees).}
\label{fig:response}
\end{figure}

\smallskip
\noindent\textbf{Accel provides a useful but noisy signal.} With all ten denoising steps, negative Accel for $\pi_{0.5}$ correlates with success across orientation means ($\rho=0.945$), with a median within-state correlation of $0.439$ (Fig.~\ref{fig:response}). Independent rescoring finds the same grid minimum in 141/400 states. The gap motivates testing whether a history of scores guides the next move (Appendix~\ref{app:response}).

\begin{table}[H]
\centering\small\setlength{\tabcolsep}{4pt}
\caption{\textbf{Feedback and stopping mechanisms.} All variants retain Accel rewards and score-based selection. Mean$\pm$SD across three matched seeds on eight tasks (Appendix~\ref{app:core_screen}).}
\label{tab:components}

\begin{tabular}{lrrr}\toprule
{Variant} & {Success (\%)} & {Queries} & {Harmed}\\\midrule
UGVS (Ours) & $\mathbf{81.25}\pm6.81$ & 7.75 & 5/192\\
{No scores} & $66.67\pm10.64$ & 7.79 & 18/192\\
{No STOP} & $79.69\pm3.12$ & 7.82 & 5/192\\\bottomrule
\end{tabular}
\end{table}

\smallskip
\noindent\textbf{Reading scores helps the actor choose camera moves.} Masking score inputs, summaries, and best-view flags leaves the Accel reward and final selection rule in place. This variant reaches 66.67\%, above Stay at 50.00\%. The full UGVS reaches 81.25\%, a paired gain of 14.58 points (95\% CI $[5.21,25.00]$). With similar query counts (7.75 vs. 7.79), it introduces 5 failures versus 18 out of 192 paired trials. The gap supports using scores to guide camera decisions (Table~\ref{tab:components}). Disabling Stop adds just 0.07 queries on average (7.82 vs. 7.75).

\smallskip
\noindent\textbf{When does homing suffice?} If mechanical zero matches the reference view, homing succeeds on all 160 starts, versus 93.13\% for UGVS (Table~\ref{tab:mount_main}). With a yaw offset, the same command misses the reference view. UGVS gains 14.69 percentage points over homing (95\% task-clustered CI $[6.25,23.44]$).

\begin{table}[H]
\centering\small
\caption{\textbf{Recovery under camera mounting offsets.} LIBERO-HVP success (\%) with $\pi_{0.5}$~\cite{pi05}, search seed 0, one initial state per task and four starts per offset. The lower panel reuses the UGVS trials from the 12 tasks held out of search training and checkpoint selection. Nonzero pools both shifted conditions.}
\label{tab:mount_main}
\begin{tabular*}{\linewidth}{@{\extracolsep{\fill}}lrrrr@{}}
\toprule
Method & $-15^\circ$ & $0^\circ$ & $+15^\circ$ & Nonzero \\
\midrule
\multicolumn{5}{@{}l}{\emph{Homing on all 40 tasks}}\\
Stay & 70.63 & 80.63 & 61.88 & 66.25\\
Homing & 62.50 & \textbf{100.00} & 77.50 & 70.00\\
UGVS (Ours) & \textbf{82.50} & 93.13 & \textbf{86.88} & \textbf{84.69}\\
\midrule
\multicolumn{5}{@{}l}{\emph{Budget-matched scans on 12 held-out tasks}}\\
Coverage & 77.08 & 83.33 & 81.25 & 79.17\\
Home-then-scan & 68.75 & 83.33 & 85.42 & 77.08\\
UGVS (Ours) & \textbf{79.17} & \textbf{91.67} & \textbf{97.92} & \textbf{88.54}\\
\bottomrule
\end{tabular*}
\end{table}

\noindent\textbf{Does the search path matter?} A robot can follow a fixed path and use Accel only to select the final view. To measure the benefit of adapting the path as observations arrive, we compare UGVS with two fixed scans (Table~\ref{tab:mount_main}, lower panel). Each method selects the visited view with the lowest Accel. UGVS and both scans share an eight-query cap and a $10^\circ$ step limit per axis. Coverage first visits the nearest corner. Home-then-scan first visits mechanical zero. Both then favor reachable points far from previous visits on a $5\times5$ grid.

Across 96 paired starts with nonzero offsets, UGVS gains 9.38 percentage points over coverage (task-clustered 95\% CI $[2.08,17.71]$). The estimated gain over home-then-scan is larger but less precise (+11.46 points, CI $[-1.04,27.08]$). UGVS achieves these gains with 7.89 queries on average, versus 7.95 for coverage and 7.93 for home-then-scan. Eight of the nine additional successes over coverage come from $+15^\circ$. At $-15^\circ$, UGVS rescues five failures but introduces four others.

\subsection{Learning Dynamics and Acquisition Cost}
\label{sec:sensitivity}
On the eight-task $\pi_{0.5}$ panel, success rises from 50.00\% with a pretrained encoder and new search heads to 88.54\% at 2048 episodes, then falls to 82.81\% at 4096 (Fig.~\ref{fig:learning}). Between 512 and 2048 episodes, mean query use drops from 7.75 to 6.55 as success improves.

\smallskip
\noindent\textbf{Training penalty.} We train a separate searcher for each value of $\lambda$ in Eq.~\ref{eq:reward}. A fourfold increase in $\lambda$ saves fewer than 0.2 queries on average (Table~\ref{tab:query_penalty}). At $\lambda=0.01$, UGVS rescues 65 failures in 192 paired trials, compared with 53 and 46 at the lower and higher penalties. This setting also introduces the fewest failures (5 versus 7 and 9). Success varies most across seeds at $\lambda=0.02$.

\begin{table}[H]
\centering\small
\caption{\textbf{Query penalty during training.} Each searcher trains for 512 episodes with $Q=8$. Success is mean$\pm$SD over three seeds on eight LIBERO-HVP tasks.}
\label{tab:query_penalty}
\begin{tabular}{@{}l@{\hspace{14pt}}r@{\hspace{14pt}}r@{}}\toprule
\makebox[41pt][l]{Penalty $\lambda$} & Success (\%) & Mean queries\\
\midrule
0.005 & $73.96 \pm 8.88$ & 7.81\\
\textbf{0.010} & $\mathbf{81.25} \pm 6.81$ & 7.75\\
0.020 & $69.27 \pm 18.11$ & 7.65\\
\bottomrule\end{tabular}
\end{table}

\noindent\textbf{Deployment budget.} At fixed weights, the cap $Q$ directly limits exploration. Raising it from four to eight yields 31 more successes in 192 trials (Table~\ref{tab:budget_summary}). Doubling it again costs 5.40 extra queries on average. The small drop in success at sixteen queries is within the variation across seeds.

\begin{table}[H]
\centering\small
\caption{\textbf{Query cap at deployment.} All caps use the same searchers trained for 3072 episodes with $Q=8$. Tasks and aggregation match Table~\ref{tab:query_penalty}.}
\label{tab:budget_summary}
\begin{tabular}{@{}l@{\hspace{14pt}}r@{\hspace{14pt}}r@{}}\toprule
\makebox[41pt][l]{Cap $Q$} & Success (\%) & Mean queries\\
\midrule
4 & $71.35\pm7.05$ & 3.50\\
6 & $82.81\pm10.25$ & 5.53\\
\textbf{8} & $\mathbf{87.50}\pm4.13$ & 6.99\\
16 & $84.38\pm4.13$ & 12.39\\
\bottomrule
\end{tabular}
\end{table}

\section{Conclusion}
{\frenchspacing
We proposed UGVS to guide head motion with uncertainty feedback from a frozen manipulation policy. A history-conditioned searcher learns where to look through camera exploration, with a scale-calibrated reward for improving the best view found so far. We constructed LIBERO-HVP and GR1-HVP and observed gains across three backbones and four physical robot tasks. Feedback ablations show that past scores help guide subsequent moves. With shifted camera mounts, UGVS outperformed mechanical homing and a fixed coverage scan. These findings suggest that robots can draw on the capabilities of a trained manipulation policy by learning to control what it observes.
\par}
\FloatBarrier
\clearpage
\linespread{1}\selectfont
\section*{LLM Usage Statement}
\noindent OpenAI ChatGPT/Codex assisted with simulation experiment code implementation, manuscript drafting, and translation.\par
\clearpage
\appendix
\twocolumn[{\centering\Large\bfseries Appendix\par\vspace{12pt}}]
\linespread{1.016}\selectfont
\newcommand{\appendixspacing}{%
  \setlength{\parskip}{.8pt plus 2pt}%
  \setlength{\textfloatsep}{12pt plus 4pt}%
  \setlength{\intextsep}{10pt plus 3pt}}
\setlength{\parskip}{5pt plus 5pt}
\setcounter{dbltopnumber}{1}

\captionsetup[table]{skip=6pt}
\setlength{\floatsep}{10pt}
\setlength{\textfloatsep}{12pt}
\setlength{\intextsep}{10pt}

\noindent Sections~\ref{app:final}--\ref{app:implementation} detail the evaluation and implementation, \ref{app:core_screen}--\ref{app:metrics} examine search and its cost, and \ref{app:proxy_bound}--\ref{app:directional_recovery} relate feedback to recovery. Sections~\ref{app:real_protocol}--\ref{app:limitations} cover the physical trials and limitations.

\section{Complete Evaluation Results}
\label{app:final}
For each backbone, the 40 LIBERO-HVP tasks yield 19200 post-search trials (ten states per task, eight starts, two execution repeats, three search seeds). The seeds share 6400 Stay and 800 reference trials. The aggregate includes all scheduled cases, including those used for checkpoint selection. Table~\ref{tab:hvp_shift} gives the original LIBERO scores from OpenPI, FluxVLA, and RLDX-1~\cite{openpilibero,fluxweights,rldx1}.

\begin{figure*}[!t]
\centering\includegraphics[width=\textwidth]{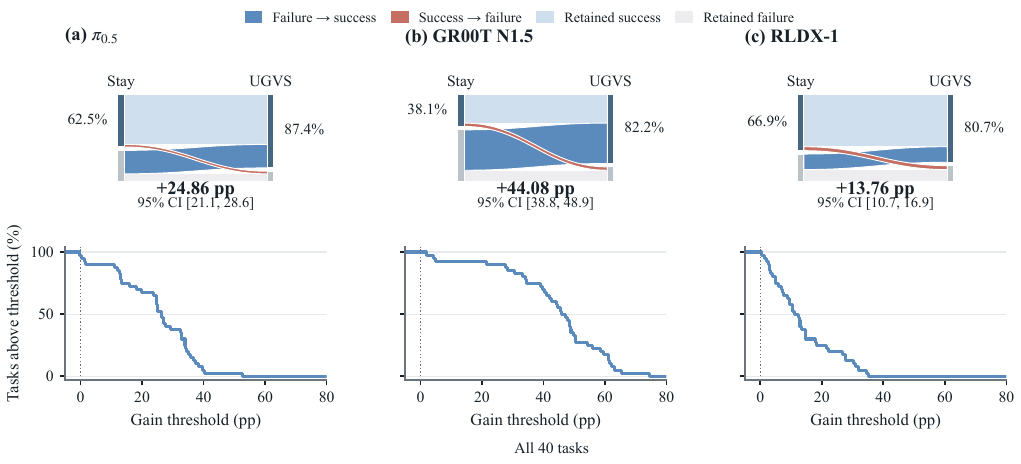}
\caption{\textbf{Paired recovery on all 40 LIBERO-HVP tasks.} Top shows outcome transitions, net gains and 95\% task-cluster intervals. Bottom shows the fraction of tasks whose mean paired gain exceeds each threshold. Seeds are averaged within tasks. Tasks receive equal weight. Table~\ref{tab:main} reports the corresponding success rates.}
\label{fig:recovery}
\end{figure*}

\noindent\textbf{Checkpoint identity and selection.} All three backbones use the U12 core (Appendix~\ref{app:implementation}) with search seeds 0/1/2. Checkpoints are fixed at updates 64/96/80 (2048/3072/2560 episodes) for $\pi_{0.5}$/GR00T/RLDX. Selection uses the three-seed mean development success, then fewer queries, then the earlier common checkpoint. Model, actor, scoring-noise, execution-noise, and configuration hashes are retained with the frozen evidence.

\noindent\textbf{Recovery by search-training exposure.} \label{app:generalization}
Table~\ref{tab:generalization_libero} separates the 20 search-training tasks, eight checkpoint-selection tasks, and 12 held-out tasks in LIBERO-HVP. Held-out tasks contribute neither search-policy updates nor checkpoint selection. The training-task rows use new initial states. Excluding all eight selection tasks leaves gains of 24.66, 44.15, and 14.70 points for $\pi_{0.5}$, GR00T, and RLDX. All three backbones also improve on the 12 held-out tasks.

\noindent\textbf{Generalization with articulated head motion.} GR1-HVP splits its tasks into 12 for search training, four for selection, and eight held out. Final evaluation states are disjoint from selection states. Table~\ref{tab:generalization_gr1} uses the final checkpoints and all 24 starts per task. Gains remain positive for all backbones after excluding selection tasks. On held-out tasks, $\pi_{0.5}$ and RLDX gain 11.46 and 21.35 points. GR00T gains 4.69 points, with an interval spanning zero.

\noindent The last block pools training and held-out tasks, excluding all selection-task states. Both tables use the original splits and checkpoints.

\noindent\textbf{Known reference views.} Execution at the supplied LIBERO reference pose reaches 95.13\%, 94.25\%, and 97.00\% for the three backbones, compared with 87.41\%, 82.19\%, and 80.68\% after UGVS. Appendix~\ref{app:mount} tests mechanical return when the installation zero is displaced.

\noindent For both tables, we average seeds within each task and use 20000 paired task bootstrap draws for percentile 95\% intervals, conditional on the fitted policies.\par\pagebreak\appendixspacing
\begingroup
\captionsetup{hypcap=false}
\noindent\begin{minipage}{\columnwidth}
\centering\small\setlength{\tabcolsep}{3pt}
\captionof{table}{\textbf{LIBERO-HVP task-group recovery.} Success (\%) and paired gain (pp), averaged over tasks and three search seeds. Parentheses give task counts.}
\label{tab:generalization_libero}
\begin{tabular}{@{}lrrr@{}}
\toprule
{Backbone} & Stay & UGVS ({Ours}) & $\Delta$ [95\% CI]\\
\midrule
\multicolumn{4}{@{}l}{\textit{{Search-training tasks, new states} (20)}}\\
$\pi_{0.5}$~\cite{pi05} & 63.44 & \textbf{88.58} & +25.15 [20.31, 29.82]\\
GR00T N1.5~\cite{groot15} & 37.56 & \textbf{81.93} & +44.36 [39.63, 48.95]\\
RLDX-1~\cite{rldx1} & 63.81 & \textbf{79.72} & +15.91 [11.66, 20.22]\\
\midrule
\multicolumn{4}{@{}l}{\textit{{Selection tasks} (8)}}\\
$\pi_{0.5}$ & 55.70 & \textbf{81.35} & +25.65 [16.20, 35.52]\\
GR00T N1.5 & 33.67 & \textbf{77.47} & +43.80 [36.90, 50.23]\\
RLDX-1 & 72.03 & \textbf{82.03} & +10.00 [5.26, 15.86]\\
\midrule
\multicolumn{4}{@{}l}{\textit{{Held-out tasks} (12)}}\\
$\pi_{0.5}$ & 65.63 & \textbf{89.48} & +23.85 [16.34, 30.59]\\
GR00T N1.5 & 41.98 & \textbf{85.78} & +43.80 [28.98, 56.98]\\
RLDX-1 & 68.70 & \textbf{81.39} & +12.69 [7.31, 19.22]\\
\midrule
\multicolumn{4}{@{}l}{\textit{{Excluding selection tasks} (32)}}\\
$\pi_{0.5}$ & 64.26 & \textbf{88.92} & +24.66 [20.54, 28.62]\\
GR00T N1.5 & 39.22 & \textbf{83.37} & +44.15 [37.92, 49.93]\\
RLDX-1 & 65.64 & \textbf{80.35} & +14.70 [11.24, 18.34]\\
\bottomrule
\end{tabular}
\end{minipage}\par\vspace{8pt}

\noindent\begin{minipage}{\columnwidth}
\centering\small\setlength{\tabcolsep}{3pt}
\captionof{table}{\textbf{GR1-HVP task-group recovery.} Same aggregation as Table~\ref{tab:generalization_libero}, with three states and eight starting views per state for each task.}
\label{tab:generalization_gr1}
\begin{tabular}{@{}lrrr@{}}
\toprule
{Backbone} & Stay & UGVS ({Ours}) & $\Delta$ [95\% CI]\\
\midrule
\multicolumn{4}{@{}l}{\textit{{Search-training tasks, new states} (12)}}\\
$\pi_{0.5}$~\cite{pi05} & 27.78 & \textbf{36.11} & +8.33 [1.16, 14.24]\\
GR00T N1.5~\cite{groot15} & 6.60 & \textbf{12.62} & +6.02 [3.01, 9.14]\\
RLDX-1~\cite{rldx1} & 8.33 & \textbf{25.23} & +16.90 [11.00, 23.26]\\
\midrule
\multicolumn{4}{@{}l}{\textit{{Selection tasks} (4)}}\\
$\pi_{0.5}$ & 11.46 & \textbf{18.75} & +7.29 [-1.39, 14.93]\\
GR00T N1.5 & 3.13 & \textbf{5.56} & +2.43 [-2.78, 9.38]\\
RLDX-1 & 7.29 & \textbf{18.06} & +10.76 [7.29, 13.89]\\
\midrule
\multicolumn{4}{@{}l}{\textit{{Held-out tasks} (8)}}\\
$\pi_{0.5}$ & 32.81 & \textbf{44.27} & +11.46 [3.47, 19.97]\\
GR00T N1.5 & 8.33 & \textbf{13.02} & +4.69 [-0.52, 10.94]\\
RLDX-1 & 7.81 & \textbf{29.17} & +21.35 [14.93, 27.78]\\
\midrule
\multicolumn{4}{@{}l}{\textit{{Excluding selection tasks} (20)}}\\
$\pi_{0.5}$ & 29.79 & \textbf{39.38} & +9.58 [4.24, 14.65]\\
GR00T N1.5 & 7.29 & \textbf{12.78} & +5.49 [2.64, 8.61]\\
RLDX-1 & 8.13 & \textbf{26.81} & +18.68 [14.10, 23.33]\\
\bottomrule
\end{tabular}
\end{minipage}\par\vspace{\baselineskip}
\endgroup

\section{Head-View Perturbation Benchmark Construction}
\label{app:perturbation}
Search training samples continuous angles. For evaluation, we assign a fixed subset of catalogue entries to each state. The two assignments below determine how often each orientation contributes to Table~\ref{tab:main}.

\noindent\textbf{LIBERO-HVP perturbation catalogue.} Let $L_y,L_p$ denote the configured yaw and pitch limits. The eight directions comprise positive and negative yaw, positive and negative pitch, and all four diagonal sign combinations. Each direction is evaluated at normalized amplitudes $1/3$, $2/3$, and $1$, scaling its nonzero yaw and pitch components by $L_y$ and $L_p$. This gives 24 nonzero configurations, including axis and corner boundaries. The reference view is evaluated separately. The catalogue and its assignment weights define a discrete distribution in normalized yaw--pitch command coordinates.

\noindent\textbf{LIBERO-HVP assignment and weights.} The camera rotates about a fixed optical center with $(L_y,L_p)=(30^\circ,20^\circ)$. Camera-only updates leave scene integration unchanged during acquisition. Number catalogue entries 1--24 by increasing amplitude and the direction order right, left, up, down, and the four signed diagonals. Three complementary groups take every third entry: $\{1,4,\ldots,22\}$, $\{2,5,\ldots,23\}$, and $\{3,6,\ldots,24\}$. Each physical state receives one group of eight starts. Across 400 final-evaluation states, the groups occur 134, 133, and 133 times. Within each of 40 tasks, ten states, eight assigned starts, and two execution noises receive equal weight; task means are then equally weighted. Every scheduled start counts equally within its state; catalogue frequencies follow the group counts above. Reported LIBERO-HVP means use these task/state/start weights.

The fully crossed diagnostic evaluates the 24 catalogue perturbations and the reference for each initial state (Appendix~\ref{app:view_baseline}).

\noindent\textbf{GR1-HVP assignment and weights.} GR1 uses articulated head control with $(L_y,L_p)=(20^\circ,8^\circ)$ and a zero roll target. Forward kinematics determine camera position and orientation. During acquisition, the object and manipulation state is held fixed; during execution, the controller holds the selected head target. The tabletop base is fixed, with waist, arm, and hand motion provided by the native manipulation policy.

The GR1-HVP catalogue is the Cartesian grid of yaw $\{-20,-10,0,10,20\}^\circ$ and pitch $\{-8,-4,0,4,8\}^\circ$, excluding the reference $(0,0)$. Number starts in yaw-major order and assign each initial state one of three residue classes of eight starts in rotation. Three initial states for each of 24 tasks give 576 matched starts, with 24 occurrences per catalogue entry and one execution per start. The task-averaged success gives equal weight to the 24 tasks, including 18 rearrangement and 6 place-and-close tasks. Each backbone has 576 executions for each fixed control and 576 per UGVS seed. The mainline uses $Q=8$ with two scoring samples per query. The checkpoint-selection panel uses four task names shared with the 24-task comparison, and eight physical states disjoint from its 72 states. Selection maximizes mean manipulation success across seeds, breaking ties by fewer queries and then the earlier checkpoint. The selected checkpoints are 3072, 1024, and 3072 training episodes in backbone order.

\noindent\textbf{Paired recovery estimates.} For GR1-HVP, we average the three UGVS seeds within each task and jointly resample the 24 task-level paired outcomes 20000 times. In backbone order, the 95\% intervals for gains over Stay are $[4.46,13.72]$, $[2.37,7.87]$, and $[13.37,21.53]$ points. Against independent random search, they are $[1.85,8.56]$, $[-1.97,3.13]$, and $[7.23,15.16]$ points. The GR00T interval against Local-Accel is $[-0.81,4.57]$ points. The LIBERO-HVP search comparison schedules five states, eight starts per state, and one execution per start, giving 1600 scheduled starts per backbone. Table~\ref{tab:acquisition_controls} uses the common completed starts: 1562, 1570, and 1576 for $\pi_{0.5}$, GR00T, and RLDX, respectively. The corresponding 38, 30, and 24 missing independent-random outcomes remove those starts from every compared method. Success in this table weights the retained starts equally, with all 40 tasks represented. Table~\ref{tab:main} uses the full Stay--UGVS evaluation described in Appendix~\ref{app:final}.

\section{Unified Core and Reproduction Settings}
\label{app:implementation}
\noindent\textbf{Training tasks and deployment.} Camera-only search training uses 20 of the 40 LIBERO-HVP tasks with 20 initial states per task, and 12 of the 24 GR1-HVP tasks with four initial states per task. PPO batches 32 complete search episodes. At deployment, the actor searches with $Q=8$, selects the lowest-Accel acquired view, and holds the camera while the frozen manipulation policy executes. Physical-robot training uses the handover task for 416 search episodes; the same searcher transfers to scanning, stacking, and placement (Appendix~\ref{app:real_protocol}).

\noindent\textbf{Compute resources.} Simulation uses NVIDIA GeForce RTX 5090 GPU workers for frozen-policy inference and parallel rollouts. The final GR1-HVP evaluation uses a pool of four eight-GPU servers (32 GPUs), with one evaluation worker per GPU. These workers process independent trials across backbones and search seeds. The lightweight GR1 search learner performs PPO updates on CPU. Physical-robot experiments use an NVIDIA GeForce RTX 4090 for the frozen manipulation model, serving both camera-search queries and manipulation execution.

\noindent\textbf{Accel computation.} For camera configuration $c$ and scoring noise $\epsilon$, let $v_0,\ldots,v_{p-1}$ be the native flow velocities in the first $p$ generation steps. We compute Accel~\cite{rao2026accel} as
\begin{equation}
\accel_p(c;\epsilon)=
\frac{p\sum_{k=1}^{p-1}\|v_k-v_{k-1}\|_2}
{\sum_{k=0}^{p-1}\|v_k\|_2}.
\label{eq:accel}
\end{equation}

The score uses a fixed action window and valid normalized channels on each model's native time grid. Prefix $p$ controls how many velocity steps are read; the manipulation sampler is unchanged. Shared scoring-noise samples yield the recorded mean $a_i$ and standard deviation $d_i$.

\noindent\textbf{Feature and motion mappings.} Visual adapters apply spatial pooling and Linear--LayerNorm--GELU projection, sharing weights across compatible camera streams within a backbone. Record fusion is linear. The context projection uses Tanh, and the head-state mapping is Linear--Tanh; their outputs are added to every record before self-attention. Padding is masked during attention and mean pooling. Continuing actions are sampled from a diagonal Gaussian with a predicted mean and globally learned standard deviations, passed through Tanh, then affinely mapped to the interval allowed by current angles, overall limits, and per-step bounds. At deployment the mean follows the same transform.

\noindent\textbf{Network.} Adapted inputs enter a shared core architecture with width 128, two self-attention layers, four heads, feed-forward width 256, and zero dropout. Actor and critic have independent weights. The actor outputs a stopping probability, motion means, and two global log-standard-deviations; the critic predicts return with a $128\to128\to1$ value head. The LIBERO $\pi_{0.5}$ U12 actor and critic contain 892549 and 908801 parameters, respectively, totaling 1801350 trainable parameters. Deployment requires only the actor. Counts include input projections and exclude the frozen manipulation model.

\noindent\textbf{Input fields.} The simulation adapters encode relative geometry as three translation coordinates and a nine-dimensional rotation matrix; translation is zero in fixed-optical-center experiments. Current state contains normalized yaw/pitch and four limit margins. Score inputs contain the mean and standard deviation; visit flags encode validity, order, current position, and best position. The context summary includes used/remaining/total budget, initial/best scores, and the number of scoring-noise samples. Task instructions condition the manipulation model and its Accel feedback.

\noindent\textbf{Model-adapter boundary.} The LIBERO backbones expose pre-language, per-camera visual features. $\pi_{0.5}$ pools visual features from each camera to $2\times2$ cells (4608 dimensions). GR00T extracts features from its Eagle vision encoder~\cite{groot15} on a $16\times16$ grid with 2048 channels, yielding 8192 pooled dimensions. RLDX extracts latest-frame features from its Qwen-based vision encoder~\cite{rldx1}, with 4096 channels, yielding 16384 pooled dimensions per camera. Each adapter projects the external and wrist views with shared visual projection weights; the external view enters query records and the wrist enters current context. RLDX queries use reset-padded native frames at offsets $[-6,-4,-2,0]$ and select frame 3 for search features, while preserving the motion module's temporal receptive field. Manipulation maintains its own native temporal history. Earlier RLDX results based on $64\times4096$ joint cognitive tokens are a separate configuration.

\noindent\textbf{Scoring and optimization.} Full native prefixes contain 10 steps for $\pi_{0.5}$ and 4 for GR00T/RLDX; the earlier short prefix contains 3. LIBERO scoring/execution windows are 10/5, 10/10, and 8/8, respectively, with 7 valid normalized channels. Search uses two fixed scoring-noise samples; execution noise is independent. Terminal states have zero remaining value. PPO uses a learning rate $3\times10^{-4}$, clip 0.2, 32 episodes per batch, 4 epochs, and minibatch size 64; $\gamma=1$, GAE 0.95, value/exploration weights 0.5/0.01, and gradient-norm cap 0.5. Action probabilities include the Jacobian of the tanh transform and valid-angle interval. Stop/motion heads are zero-initialized. Motion log-standard-deviation starts at $-0.5$ and is bounded to $[-5,1]$. Exploration regularization combines stop entropy with dimensionless motion entropy weighted by a stop-gradient continuation probability.

\noindent\textbf{Scale and budget.} After each batch, reward scale updates to the cumulative median of mandatory initial-query scores and remains fixed during advantage computation and optimization. $Q=8$ includes the initial query, up to six active queries, and any required return verification. No requery occurs if the final position is already occupied, so fixed-query search can incur only 7 charged queries. The query cost is $\lambda=0.01$. Changing deployment $Q$ and retraining under a different budget are separate experiments.

\noindent\textbf{Articulated-head configuration.} GR1 supplies head-camera observations to a backbone-specific adapter, with missing auxiliary observations represented by $w_t=0$. State/context conditioning, the history core, visited pooling, and actor/critic heads follow the shared architecture. On GR1, we use the FluxVLA Engine RoboCasa checkpoints~\cite{fluxvla} for $\pi_{0.5}$ (full data, step 100000) and GR00T N1.5 (30 demonstrations per task, step 30000), and RLWRLD's RLDX-1-FT-GR1~\cite{rldx1}. All three GR1 backbones generate 16-action chunks with 29 valid channels for the arms, hands, and waist. $\pi_{0.5}$ scores and executes the first 8 actions, while GR00T and RLDX score and execute all 16; separate yaw/roll/pitch control supplies active head motion. Reward scale updates by batch. Appendix~\ref{app:perturbation} specifies the view protocol.

\begin{figure*}[!t]
\centering
\includegraphics[width=.99\textwidth]{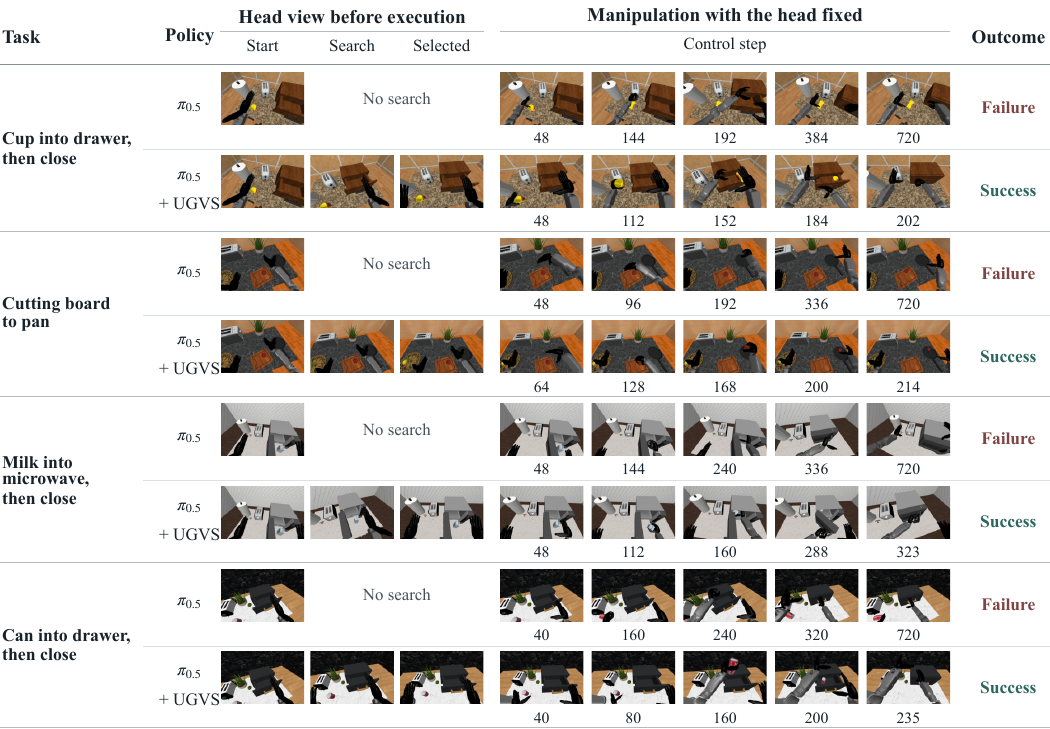}
\caption{\textbf{Paired execution on GR1-HVP.} Within each task, the upper and lower rows share the same frozen $\pi_{0.5}$, initial physical state, head perturbation, and execution-noise seed. We replay the recorded head movements and execute the manipulation policy in closed loop under each condition. For the three newly recorded pairs, the first manipulation input in both arms matches its archived hash. Frames and outcome labels show the displayed executions. Numbers denote control steps.}
\label{fig:gr1_demo_cases}
\end{figure*}

\noindent\textbf{Execution with the articulated head.} Figure~\ref{fig:gr1_demo_cases} follows the articulated head through search and the two hands through manipulation. On the cup task, the fixed-view policy leaves the yellow cup on the counter. After search, one hand places the cup in the drawer and the other closes it. The fourth row extends the can-and-drawer sequence from Fig.~\ref{fig:recovery_cases} with intermediate execution frames.

\section{Architecture Ablations and Initialization}
\label{app:core_screen}
\label{app:lineage}
LIBERO camera exploration uses 20 tasks with 20 initial states each. The fixed selection panel uses 8 tasks with 2 initial states, 2 starting orientations, and 2 execution-noise samples each, for 64 trials per seed.

The $\pi_{0.5}$ search encoder inherits earlier fixed-candidate pretraining. Action heads are newly constructed, the critic is independently initialized, and seeds share initial weights. The earlier encoder's eight tasks and 16 initial states are included in camera exploration and are distinct from the evaluation initial states; its 32768 decisions and earlier feature acquisition count as initialization cost. The zero-episode point therefore uses a pretrained encoder with newly initialized heads. The present GR00T/RLDX adapters and core are randomly initialized separately for each seed and trained to 3072 episodes; RLDX deploys the development-selected 2560-episode checkpoint. Each backbone is compared with its own paired Stay baseline under the stated initialization and training schedule.

Table~\ref{tab:structure_screen} retains all 11 configurations at matched 512 episodes. U0 uses late state fusion, linear context, and auxiliary views in context; 1 denotes early state fusion, 2 adds context Tanh, 3 moves the auxiliary view into records with learnable weighted fusion, and T adds a projection of frozen text features. U12 is the main-text architecture. T comparisons evaluate an extra text branch while preserving the manipulation model's instruction input. U3 and its combinations change parameters as well as wiring.
\begin{table}[!htbp]
\centering\small\setlength{\tabcolsep}{3pt}
\caption{\textbf{Architecture ablations on the selection panel.} Success (\%) is mean$\pm$sample SD across three seeds; rescued/harmed counts refer to 192 paired trials. Direct execution at 50.00\% and the original reference at 90.625\% apply only to this development panel. U12 is UGVS (Ours).}
\label{tab:structure_screen}
\renewcommand{\arraystretch}{1.12}
\begin{tabular*}{\linewidth}{@{\extracolsep{\fill}}lrrrr@{}}
\toprule
\makebox[44pt][l]{Variant} & \makebox[62pt][r]{Success (\%)} & Queries & Rescued & Harmed \\
\midrule
U0 & $70.31 \pm 13.89$ & 7.84 & 53 & 14 \\
U1 & $74.48 \pm 3.61$ & 7.77 & 52 & 5 \\
U2 & $73.44 \pm 4.13$ & 7.75 & 51 & 6 \\
U3 & $76.04 \pm 0.90$ & 7.78 & 55 & 5 \\
\textbf{U12} & $\mathbf{81.25} \pm 6.81$ & 7.75 & 65 & 5 \\
U13 & $73.96 \pm 14.09$ & 7.80 & 54 & 8 \\
U23 & $73.44 \pm 10.94$ & 7.75 & 55 & 10 \\
U123 & $73.44 \pm 6.81$ & 7.78 & 56 & 11 \\
U0T & $72.40 \pm 5.02$ & 7.78 & 51 & 8 \\
U12T & $72.92 \pm 5.92$ & 7.83 & 55 & 11 \\
U123T & $68.23 \pm 2.39$ & 7.77 & 45 & 10 \\
\bottomrule
\end{tabular*}
\end{table}
\begin{table}[!htbp]
\centering\small
\caption{\textbf{Ablations by search seed at 512 episodes.} Each seed column counts successes on the same 64 starts. Stay succeeds on 32. Rescue and harm are pooled counts relative to Stay across 192 trials. The last two rows use the default weights with a lower deployment cap.}
\label{tab:mechanism_screen}
\begin{tabular*}{\linewidth}{@{\extracolsep{\fill}}lrrrrr@{}}
\toprule
Variant & Seed 0 & Seed 1 & Seed 2 & Rescue & Harm\\
\midrule
UGVS (U12) & 47 & 55 & 54 & 65 & 5\\
No scores & 35 & 48 & 45 & 50 & 18\\
No Stop & 51 & 49 & 53 & 62 & 5\\
\midrule
$\lambda=0.005$ & 41 & 49 & 52 & 53 & 7\\
$\lambda=0.020$ & 31 & 52 & 50 & 46 & 9\\
\midrule
$Q=4$ & 38 & 43 & 46 & 45 & 14\\
$Q=6$ & 36 & 54 & 48 & 53 & 11\\
\bottomrule
\end{tabular*}
\end{table}

The default penalty ($\lambda=0.01$) yields the most successes among the three penalties for each seed (Table~\ref{tab:mechanism_screen}). Seed~0 accounts for 16 of the 23 fewer successes at $\lambda=0.02$. The two reduced caps incur 3.42 and 5.66 mean queries, respectively. Appendix~\ref{app:budget_extension} repeats the budget comparison after longer training.

Both U12 and U3 extend to 4096 episodes, retaining all measured endpoints and all seeds. At 3072 episodes U12 obtains 85.94/92.19/84.38\% across seeds, versus 79.69/82.81/84.38\% for U3. Development comparisons use 20000 paired task/initial-state resamples conditional on fitted policies; crossed seed/task/initial-state resampling is retained as a sensitivity analysis. Neither interval is adjusted for model selection. For score removal, these intervals are $[-25.00,-5.21]$ and $[-27.60,-3.65]$ percentage points, respectively.

\noindent\textbf{Feature choice and search cost.} To assess the trade-off across backbones, we compare the shared architecture with earlier backbone-specific searchers. With full scoring on all 40 tasks, the earlier models reach 89.06\%, 78.51\%, and 86.55\% for $\pi_{0.5}$, GR00T, and RLDX, respectively. The shared architecture reaches 87.41\%, 82.19\%, and 80.68\%. The largest change occurs for RLDX. The shared searcher uses visual features in place of joint cognitive features and averages 4.86 queries, down from about 7.75, with lower success on 38 of 40 tasks. State fusion, initialization, and checkpoint selection also differ, so these comparisons measure the combined effect of the design changes.

\section{Short-Prefix Search Controls}
\label{app:seeds}
\label{app:strategies}
\noindent\textbf{Selecting from the same views.} Does choosing the lowest Accel help if the search path is fixed? We compare two rules on the exact views visited by Local-Accel. One selects the minimum. The other draws a visited view at random. Both incur the same acquisition cost. This isolates the choice among acquired views. Table~\ref{tab:acquisition_controls} varies the path instead.

\begin{table}[!htbp]
\centering\small
\caption{\textbf{Three-step scoring on 12 held-out LIBERO-HVP tasks.} The frozen policy is $\pi_{0.5}$~\cite{pi05}. Success and harm are percentages of trials. Queries are mean counts per search.}
\label{tab:short_prefix_controls}

\begin{tabular}{lrrr}\toprule
{Method} & {Success} & {Queries} & {Harm}\\\midrule
{Base Policy} &65.63&0.00&0.00\\
Local-Accel &67.34&7.82&6.93\\
Random-from-local &67.08&7.82&6.77\\
UGVS (Ours) &\textbf{77.78}&6.82&7.17\\\bottomrule
\end{tabular}
\end{table}

The two selection rules differ by just 0.26 percentage points (Table~\ref{tab:short_prefix_controls}). On this panel, choosing among locally acquired views has little effect on mean success. With the same three-step score, the earlier UGVS searcher trained for 2048 episodes per seed rescues 19.32\% of trials and introduces failures in 7.17\%, a net gain of 12.15 points over direct execution.

\noindent\textbf{Three-step scoring with GR00T.} On all 40 tasks, the three search seeds reach 67.77\%, 74.45\%, and 79.31\%. They share 6400 Stay and 800 reference trials, with 19200 post-search trials in total. Mean success rises from 38.11\% to 73.84\%. Rescues (41.49\%) and new failures (5.76\%) yield a gain of 35.73 points (task-clustered 95\% CI $[31.37,39.99]$). Both short-prefix studies use the earlier architectures. Appendix~\ref{app:sensitivity} compares prefix lengths with the architecture fixed within each backbone.

\section{Recovery under Mounting Offsets}
\label{app:mount}

\noindent\textbf{Geometry and pairing.} With mounting offset $\delta$, mechanical yaw $h$ gives physical yaw $\psi=\delta+h$. The controller can command $h\in[-15^\circ,15^\circ]$. The reference lies at $h=-\delta$, so it remains reachable at the boundary for both nonzero offsets. The four mechanical starts $(\pm10^\circ,\pm10^\circ)$ share the same initial scene within a task. We hold execution noise fixed across methods at each start.

\noindent\textbf{Checkpoint and sampling unit.} Both panels of Table~\ref{tab:mount_main} use the searcher at update 64 (2048 episodes) with ten-step scoring. The upper panel contains 480 distinct starts and 1440 executions. We match all 144 UGVS trials in the lower panel by task, initial state, starting angles and offset. To form paired intervals we resample tasks 20000 times within each panel, keeping all methods, starts and offsets together for each sampled task.

\begin{table}[H]
\centering\small
\caption{\textbf{Changes in paired outcomes by mounting offset.} Each entry gives rescues / new failures when switching from the indicated control to UGVS. Each offset contributes 160 pairs per column on all tasks and 48 on held-out tasks.}
\label{tab:structured_scan}
\begin{tabular*}{\linewidth}{@{\extracolsep{\fill}}lrrrr@{}}
\toprule
& \multicolumn{2}{c}{All 40 tasks} & \multicolumn{2}{c}{12 held-out tasks}\\
\cmidrule(lr){2-3}\cmidrule(l){4-5}
Offset & Stay & Homing & Coverage & Home-then-scan\\
\midrule
$-15^\circ$ & 30/11 & 40/8 & 5/4 & 9/4\\
$0^\circ$ & 27/7 & 0/11 & 5/1 & 6/2\\
$+15^\circ$ & 45/5 & 24/9 & 8/0 & 6/0\\
\midrule
Nonzero & 75/16 & 64/17 & 13/4 & 15/4\\
All & 102/23 & 64/28 & 18/5 & 21/6\\
\bottomrule
\end{tabular*}
\end{table}

\noindent\textbf{Scan construction.} Each scan plans six moves, reserving one query for the start and one for possible return verification. After the first move it repeatedly selects the reachable, unvisited grid point whose normalized distance to its nearest visited neighbor is largest. The grid spans the mechanical yaw and pitch ranges. This fixes the path before observing any scores.

Table~\ref{tab:structured_scan} separates the direction of the gains. Homing succeeds in 100 of 160 trials at $-15^\circ$ and 124 at $+15^\circ$. UGVS narrows this difference to seven trials (132 vs.\ 139). The larger gain over homing thus occurs at $-15^\circ$ (32 of 47 net recoveries), while the gain over coverage on held-out tasks concentrates at $+15^\circ$. Against Stay on all 320 shifted starts, the paired gain is 18.44 points (95\% CI $[12.50,24.38]$). This experiment counts the initial observation for every method. Stay, homing, and UGVS therefore average 1.00, 2.00, and 7.90 queries. In Table~\ref{tab:main}, Stay proceeds directly to manipulation with zero search queries.

\noindent\textbf{Earlier three-step, three-seed comparison.} We use the same offsets, yaw domain, and four starts, fixing each model across offsets. The 12 tasks use official initial-state indices 40, 44, and 48. Two executions per search give 2268 searches and 4536 trials. We analyze the two prespecified nonzero-offset groups and retain 72 matched reference-view executions from the same 36 initial states and execution noises outside the search.

With nonzero offsets, Stay, homing, Local-Accel, and UGVS achieve 66.84\%, 65.97\%, 66.67\%, and 80.73\%. UGVS gains 13.89, 14.76, and 14.06 pp over the three baselines, with paired 95\% intervals $[7.64,20.14]$, $[7.87,22.28]$, and $[7.75,20.08]$. Intervals average seeds within tasks and resample 12 tasks in 10000 draws, preserving shared controls. UGVS seed rates are 81.08\%, 76.39\%, and 84.72\%, and it averages 6.75 queries versus 7.82 for Local-Accel. Against Stay, nine tasks improve, two tie, and one declines. At pitch $\pm10^\circ$, success rises from 43.40\% to 72.57\% for starts at physical yaw $\pm25^\circ$ and changes from 90.28\% to 88.89\% at $\pm5^\circ$. At aligned zero, homing at the original reference reaches 98.61\% versus UGVS's 89.58\%.

\section{Aggregating View Responses and Assessing Score Reliability}
\label{app:response}

\noindent\textbf{Full-view diagnostic.}\label{app:view_baseline}
The assignments in Table~\ref{tab:main} give each initial state eight perturbed views. To compare orientations on identical scenes, we evaluate $\pi_{0.5}$ at all 24 perturbations and the reference view for each of 400 states across 40 tasks. Two executions per view give 20000 trials. Success falls from 761/800 (95.13\%) at the reference to 12034/19200 (62.68\%) across perturbations. The 95\% interval for this loss is $[26.65,38.45]$ percentage points from 20000 task bootstrap draws.

\noindent\textbf{Ranking views.} We compute Accel from the ten recorded flow velocities over ten action positions and seven channels. To assess whether a direction works well on average, we first average negative Accel and success over ten states per task and then over tasks. We compute Spearman's $\rho$ across the 25 resulting pairs. To assess whether the score ranks views of a given scene, we compute the same correlation across orientations separately for each state. Figure~\ref{fig:response} uses cubic interpolation for the two maps and a least-squares line in panel (c). All rankings use the measured values.

\noindent\textbf{Independent rescoring.} We score the same 25 observations twice, using noise samples 0 and 1 for selection and samples 2 and 3 for an independent ranking. Execution uses separate noise. The within-state correlation is defined for 386 of 400 states. The other 14 have constant outcomes across orientations.

\noindent\textbf{What changes with a longer scoring horizon?} On the same observations and recorded outcomes, the three-step prefix yields correlations of 0.905 across orientation means and 0.313 within states (median). Extending scoring to ten steps raises the number of states with a reproducible minimum from 50 to 141. Even then, independent rankings disagree on the minimum in 259 states.

Selecting the lowest score from the full grid gives 609 successes with three steps and 644 with ten, out of 800 trials. Relative to the reference view, the longer prefix introduces 40 fewer failures (128 vs.\ 168) and rescues five fewer failures (11 vs.\ 16), accounting for the 35 additional successes. This comparison holds the entire candidate set fixed. In deployment the searcher also determines which views enter that set.

\section{Scoring Horizon in Search Training}
\label{app:sensitivity}
\noindent\textbf{Matched training runs.} A longer scoring horizon can change the views a searcher visits during training as well as the view it ultimately selects. We train two searchers for each backbone, one with three scoring steps and one with all native steps. Both use the same initialization, feature interface, seed, and training schedule of 256 episodes in eight updates. Each computes its own reward scale from its initial scores. We evaluate both searchers and the same direct-execution baseline on eight tasks, with two initial states, two perturbed views per state, and two execution noise samples per view.

\begin{table}[!htbp]
\centering\small\setlength{\tabcolsep}{3pt}
\caption{\textbf{Effect of scoring horizon during learning.} Successes in 64 trials per model on the selection panel, with one training seed. $\Delta$ gives the gain in percentage points from using the full trajectory.}
\label{tab:prefix_pilot}

\begin{tabular}{lrrrr}\toprule
{Model} & {Base} & $p=3$ & {Full prefix} & $\Delta$\\\midrule
$\pi_{0.5}$~\cite{pi05} & 32 & 29 & 35 ($p=10$) & +9.38\\
GR00T~\cite{groot15} & 19 & 12 & 16 ($p=4$) & +6.25\\
RLDX-1~\cite{rldx1} & 49 & 40 & 45 ($p=4$) & +7.81\\
\bottomrule\end{tabular}
\end{table}

Full scoring yields six, four, and five additional successes for $\pi_{0.5}$, GR00T, and RLDX, respectively (Table~\ref{tab:prefix_pilot}). The corresponding task-paired 95\% bootstrap intervals are $[-3.12,23.44]$, $[-1.56,17.19]$, and $[0.00,15.62]$ percentage points. All include zero. At this stage of training, GR00T and RLDX still trail direct execution even with full scoring.

The fixed grid in Appendix~\ref{app:response} isolates how the scoring horizon affects ranking. Here the horizon also affects the scale of the learning signal and the trajectory of camera movements. These two comparisons distinguish changes in ranking on a fixed set of views from changes in the performance of the entire search policy.

\section{Search Budgets and Learning Dynamics}
\label{app:budget_extension}

To separate limited training from limited deployment budget, we fix the three U12 policies at 3072 episodes and change the query cap on the same development cases. Each seed is evaluated on 8 tasks, 2 initial states per task, 2 starts, and 2 execution-noise samples, totaling 64 manipulation trials. All four budget conditions share these cases. Training always uses $Q=8$, with no optimization for smaller budgets.
\begin{figure}[!tbp]
\centering\includegraphics[width=\linewidth]{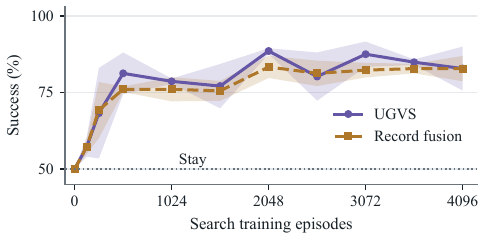}
\caption{\textbf{Learning to acquire viewpoints.} UGVS and record fusion evaluated on the same eight-task panel. Lines show the three-seed means and bands show sample SD. The dotted line marks Stay.}
\label{fig:learning}
\end{figure}
\begin{figure*}[!t]
\centering\includegraphics[width=\textwidth]{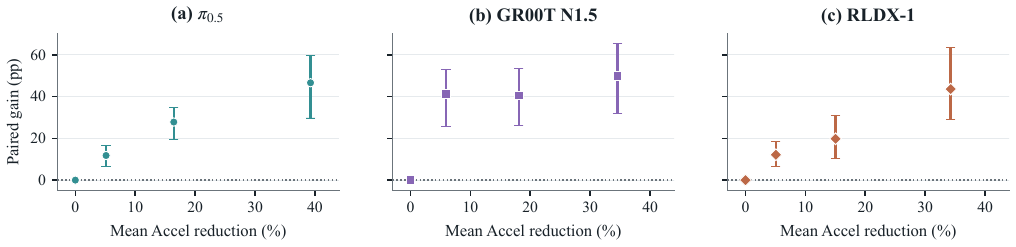}
\caption{\textbf{Feedback reduction and paired recovery.} Each point summarizes one fixed reduction bin over the 12-task panel: its horizontal position is the observed mean fractional Accel reduction, and its vertical position is the UGVS--Stay success gain. Error bars are 95\% task-cluster intervals. Counts and within-bin success rates appear in Table~\ref{tab:feedback_pairs}.}
\label{fig:feedback_recovery}
\end{figure*}

\begin{table}[!htbp]
\centering\small
\caption{\textbf{Success counts at fixed search weights.} Each seed uses 64 matched trials with its 3072-episode checkpoint. The last column counts additional successes relative to the four-query cap across the three seeds.}
\label{tab:mature_budget}
\begin{tabular*}{.96\linewidth}{@{\extracolsep{\fill}}lrrrrr@{}}
\toprule
$Q$ & Seed 0 & Seed 1 & Seed 2 & Total & $\Delta$ vs.\ 4\\
\midrule
4 & 46 & 52 & 39 & 137 & ---\\
6 & 54 & 59 & 46 & 159 & $+22$\\
8 & 55 & 59 & 54 & 168 & $+31$\\
16 & 52 & 57 & 53 & 162 & $+25$\\
\bottomrule
\end{tabular*}
\end{table}

The searcher observes the remaining budget, so changing $Q$ can redirect the first move and all subsequent queries. The four-query path need not be a prefix of the eight-query path. Table~\ref{tab:mature_budget} shows that every seed improves from four to eight queries. From six to eight, seed~2 accounts for eight of the nine additional successes. Extending the cap to sixteen costs one to three successes per seed.

At 3584 episodes, U12 obtains 55/64, 54/64, and 54/64 successes, totaling 163/192 (84.90\%) with 6.70 mean queries. U3 obtains 53/64, 54/64, and 52/64, totaling 159/192 (82.81\%) with 5.35 queries. At 4096 episodes both reach 159/192 (82.81\%). Figure~\ref{fig:learning} includes all these measured endpoints.

\section{Paired Metrics and Query-Cost Accounting}
\label{app:metrics}
\noindent\textbf{Success, rescue, and harm.} Each paired case shares the instruction, object/arm initial state, starting orientation, and execution noise. For the main simulation comparison, success is first averaged across cases and search seeds within each task, then equally across tasks. The matched-start aggregation for Table~\ref{tab:acquisition_controls} is specified in Appendix~\ref{app:perturbation}. Gain $\Delta$ is post-search success minus direct-execution success. A rescue changes a direct-execution failure to success; harm changes a direct-execution success to failure. Both rates use all paired cases as their denominator, so gain equals rescue rate minus harm rate. Rates are reported as percentages and gains as percentage points. Task-cluster intervals resample tasks, preserving reused baselines, execution repeats, and search seeds within each cluster, conditional on the fitted policies. Development and historical analyses retain their stated resampling units.

\noindent\textbf{Acquisition cost.} A viewpoint query scores one acquired observation with two noise members. The acquisition budget counts initial scoring, new views, and required return verification. Manipulation-model calls during task execution are counted separately. On the physical robot, acquisition includes head motion, settling, image capture, and frozen-model scoring.

\section{Uncertainty and Manipulation Risk}
\label{app:proxy_bound}
We relate the acquisition objective to downstream recovery through a local score--risk alignment model. Fix a scene $x$, instruction, arm state, and frozen manipulation policy. Let $L_x(c)\in[0,1]$ be the probability of eventual closed-loop failure when manipulation starts from camera configuration $c$, and $U_x(c)$ the expected query score. Camera motion changes the conditioning observation while preserving the manipulation initial state. The following local alignment assumption connects initial generative uncertainty to closed-loop risk.

\noindent\textbf{Local alignment assumption.} For the reachable set $\mathcal C$, suppose there exist $\alpha_x$, $\beta_x\geq0$, and $\varepsilon_x\geq0$ such that
\begin{equation}
\left|L_x(c)-\alpha_x-\beta_x U_x(c)\right|\leq\varepsilon_x,
\quad c\in\mathcal C.
\label{eq:proxy_alignment}
\end{equation}
The scene-local residual $\varepsilon_x$ captures the discrepancy between score and task risk. On the finite visited set $\mathcal V$ containing $c_0$, additionally assume $|\widehat U_x(c)-U_x(c)|\leq\eta_x$ simultaneously for all acquired views.

\noindent\textbf{Conditional recovery bound.} Let $\widehat c=\arg\min_{c\in\mathcal V}\widehat U_x(c)$. Then
\begin{equation}
\begin{aligned}
L_x(c_0)-L_x(\widehat c)
&\geq \beta_x[\widehat U_x(c_0)-\widehat U_x(\widehat c)]\\
&\quad-2\varepsilon_x-2\beta_x\eta_x.
\end{aligned}
\label{eq:recovery_bound}
\end{equation}
To see this, apply Eq.~\ref{eq:proxy_alignment} at both views to obtain $L_x(c_0)-L_x(\widehat c)\geq\beta_x[U_x(c_0)-U_x(\widehat c)]-2\varepsilon_x$, then bound the two score-estimation errors. The conditional lower bound becomes positive when feedback gain exceeds the alignment and estimation errors.

\noindent\textbf{Why learning the visited set matters.} Define acquisition error $A_x(\mathcal V)=\min_{c\in\mathcal V}U_x(c)-\inf_{c\in\mathcal C}U_x(c)\geq0$. The same assumptions give
\begin{equation}
L_x(\widehat c)-\inf_{c\in\mathcal C}L_x(c)
\leq \beta_x A_x(\mathcal V)+2\beta_x\eta_x+2\varepsilon_x.
\label{eq:acquisition_bound}
\end{equation}
Empirical minimization gives $U_x(\widehat c)\leq\min_{c\in\mathcal V}U_x(c)+2\eta_x$; applying the alignment upper bound at $\widehat c$ and lower bound over $\mathcal C$ completes the result. Reaching views with lower expected scores within the query budget reduces acquisition error. The objective in Eq.~\ref{eq:reward}, with fixed $s_r$ and no discounting, satisfies
$\sum_{t=0}^{T-1}r_t=\frac{a_0^*-a_T^*}{s_r}-\lambda\sum_{t=0}^{T-1}\Delta Q_t.$
The mandatory initial query has a fixed cost; subsequent costs include any charged return. Thus reward maximization trades observed feedback improvement against acquisition cost.

\begin{table}[!b]
\centering\footnotesize\setlength{\tabcolsep}{2pt}
\caption{\textbf{Feedback reduction and paired outcomes on this panel.} $N/T$ counts search/execution records and contributing tasks. Stay and UGVS are percentages within the same bin; $\Delta$ and its 95\% interval are percentage points. The zero-reduction group has identical recorded outcomes.}
\label{tab:feedback_pairs}
\renewcommand{\arraystretch}{1.13}\begin{tabular}{lrrrrr}\toprule
$g$ (\%) & $N/T$ & Stay & \shortstack{UGVS\\(Ours)} & $\Delta$ & {Gain interval}\\\midrule
\multicolumn{6}{l}{$\pi_{0.5}$~\cite{pi05}}\\
0 & 882/12 & 84.35 & 84.35 & +0.00 & $[0.00,0.00]$\\
(0, 10] & 1604/12 & 79.18 & 90.96 & +11.78 & $[6.72,16.58]$\\
(10, 25] & 1810/12 & 61.27 & 89.06 & +27.79 & $[19.24,34.87]$\\
>25 & 1464/12 & 44.88 & 91.46 & +46.58 & $[29.74,59.49]$\\
\midrule
\multicolumn{6}{l}{GR00T N1.5~\cite{groot15}}\\
0 & 158/11 & 52.53 & 52.53 & +0.00 & $[0.00,0.00]$\\
(0, 10] & 676/12 & 45.27 & 86.54 & +41.27 & $[25.72,53.15]$\\
(10, 25] & 2262/12 & 44.56 & 85.10 & +40.54 & $[26.08,53.59]$\\
>25 & 2664/12 & 38.33 & 88.14 & +49.81 & $[31.82,65.50]$\\
\midrule
\multicolumn{6}{l}{RLDX-1~\cite{rldx1}}\\
0 & 1430/12 & 70.07 & 70.07 & +0.00 & $[0.00,0.00]$\\
(0, 10] & 2414/12 & 71.96 & 84.09 & +12.14 & $[6.54,18.62]$\\
(10, 25] & 1668/12 & 66.01 & 85.79 & +19.78 & $[10.27,31.03]$\\
>25 & 248/10 & 47.18 & 90.73 & +43.55 & $[28.93,63.43]$\\
\bottomrule\end{tabular}
\end{table}

\begin{figure*}[!t]
\centering
\includegraphics[width=.99\textwidth]{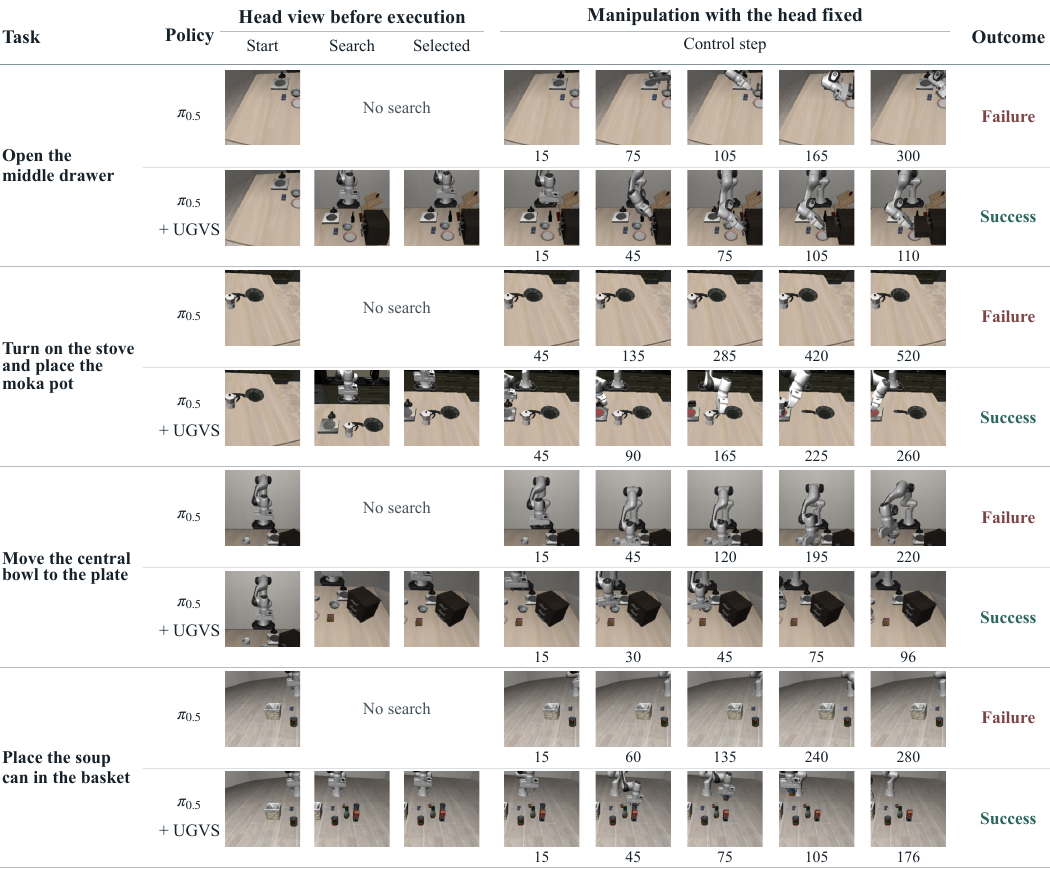}
\caption{\textbf{Paired execution on LIBERO-HVP.} For each task, the upper row shows the frozen $\pi_{0.5}$ acting from the perturbed start. In the lower row, UGVS first selects a view and the same policy then executes. We render the stored action sequences from the paired simulator state. For all eight executions, the terminal outcome and control-step count agree with the archived evaluation. Numbers below the frames are execution steps.}
\label{fig:libero_demo_cases}
\end{figure*}

\begin{figure*}[!t]
\centering
\includegraphics[width=.99\textwidth]{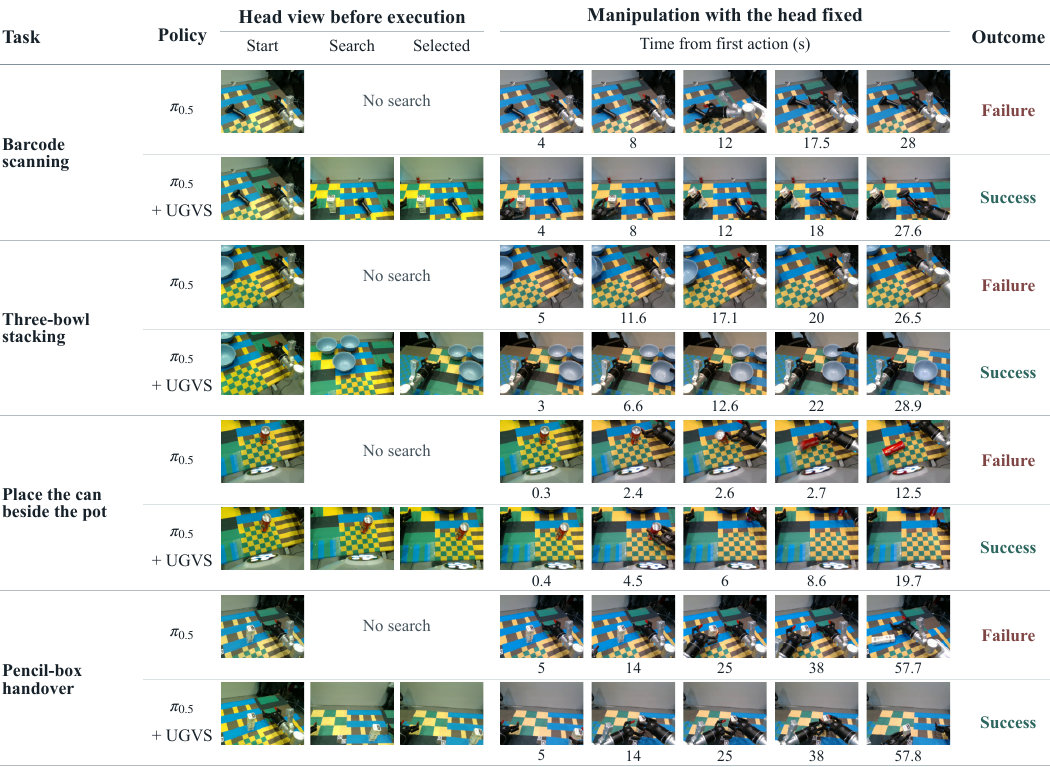}
\caption{\textbf{Real-robot manipulation from the original and selected views.} Each task pairs direct execution (upper row) with UGVS (lower row). The head camera shows the initial view, the views visited during search, and five frames from each execution. Times are relative to manipulation onset.}
\label{fig:real_demo_cases}
\end{figure*}

\section{Paired Feedback--Recovery Analysis}
\label{app:feedback_pairs}
We analyze 57600 manipulation records. For each search run, fractional reduction is $g=(a_0-a_T^*)/a_0$; every initial score is finite and positive. We retain all records in four common bins: zero (tolerance $10^{-8}$), $(0,0.10]$, $(0.10,0.25]$, and $>0.25$. Figure~\ref{fig:feedback_recovery} and Table~\ref{tab:feedback_pairs} use the 12-task panel, with 5760 records per model. Counts include paired outcomes across search seeds and execution repeats. All-task aggregates are preserved in the analysis data.

\begin{figure}[!t]
\centering\includegraphics[width=\linewidth]{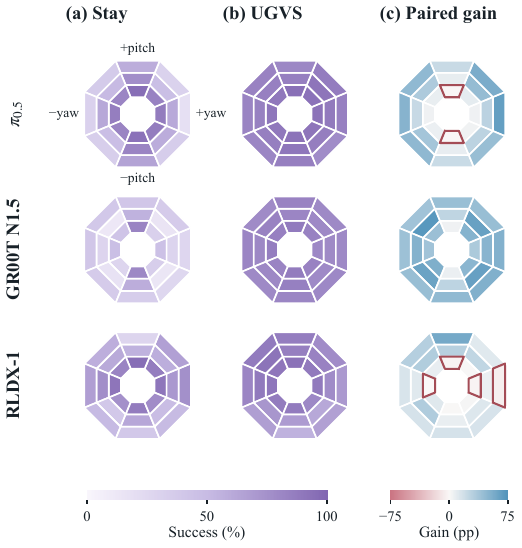}
\caption{\textbf{Recovery across the perturbation catalogue.} Rows are backbones; columns show Stay success, UGVS success, and paired gain on all 40 LIBERO-HVP tasks. Each sector is one yaw/pitch direction and each ring one amplitude. Color encodes task-averaged values; red outlines identify negative gains. Directions represent normalized command coordinates. Appendix~\ref{app:directional_recovery} analyzes these starts. The reference is evaluated separately.}
\label{fig:directional_recovery}
\end{figure}

These post hoc bins describe the association between feedback reduction and paired recovery. Point estimates divide summed outcomes by bin counts, weighting observed records within each group. We draw 20000 task-cluster bootstrap samples with seed 20261107, preserving search seeds, initial states, views, execution repeats, and baseline reuse within each sampled task. Each draw recomputes paired Stay and UGVS rates. Intervals describe the fitted policies and the specified grouping.

Positive score-reduction bins have positive paired gains in all evaluated models. Their baseline difficulty and sample counts differ. For example, the $>25\%$ bin has 1464/2664/248 records for $\pi_{0.5}$/GR00T/RLDX. The grouping measures the association between feedback improvement and recovery. The explicit-feedback ablation tests the separate question of whether reading that feedback helps the policy acquire views.

For $\pi_{0.5}$ and RLDX, larger feedback decreases accompany larger paired gains; GR00T benefits across positive-decrease groups without the same increasing trend. 

\section{Recovery Across Perturbation Directions}
\label{app:directional_recovery}

Figure~\ref{fig:directional_recovery} resolves the all-task recovery results by starting orientation. For each of the 24 perturbed views, we average paired outcomes within each task and then weight all 40 tasks equally. Stay and UGVS share starts within each cell. The complementary assignment rule determines which initial states contribute to each view. The three rings follow the normalized amplitudes $1/3$, $2/3$, and $1$ from inside to outside.

The panels expose where the mean recovery comes from. GR00T gains across all catalogue views, while $\pi_{0.5}$ and RLDX have small declines at some starts alongside larger recoveries elsewhere. Starting direction and amplitude therefore affect the value of search. Displaying Stay and UGVS together makes these differences interpretable in relation to the frozen policy's initial robustness.

\noindent\textbf{Execution from different starting views.} Figure~\ref{fig:libero_demo_cases} shows a different task from each of the four LIBERO suites. The virtual head starts at four distinct perturbations. On the stove task, the fixed view shows the moka pot and pan while the burner lies outside the frame. From the selected view, the burner is visible as the gripper switches it on and then moves the pot. The three head views in the UGVS row precede the first manipulation action.

\section{Real-Robot Protocol and Paired Outcomes}
\label{app:real_protocol}

\noindent\textbf{Model and camera interface.} The physical robot uses a head camera and two wrist cameras. We use a frozen $\pi_{0.5}$ fine-tuned on teleoperated demonstrations of all four tasks. Head observations form search records, and wrist observations provide auxiliary context. Head motion is controlled through measured yaw and pitch. The native model generates 16-action chunks with 16 active arm-and-gripper channels. Accel uses all 10 denoising steps over this action window and two shared scoring-noise samples per search. Once a view is selected, the original manipulation controller runs with the head held at that setting.

\noindent\textbf{Camera-only training.} The evaluated searcher uses the width-128 core, trained on the handover task with seed 7. The checkpoint follows 416 camera-search episodes, or 13 updates of 32 complete episodes. The camera domain is $[-30^\circ,30^\circ]$ yaw and $[-22^\circ,8^\circ]$ pitch, with per-move limits of $10^\circ$ and $5^\circ$, respectively. We use $Q=8$, query cost $0.01$, and the shared PPO settings in Appendix~\ref{app:implementation}. The reward scale is updated from accumulated initial-query scores. Barcode scanning, three-bowl stacking, and placement near a pot use this same handover-trained checkpoint.

\begin{figure}[!t]
\centering\includegraphics[width=\linewidth,trim=3bp 8bp 36bp 11bp,clip]{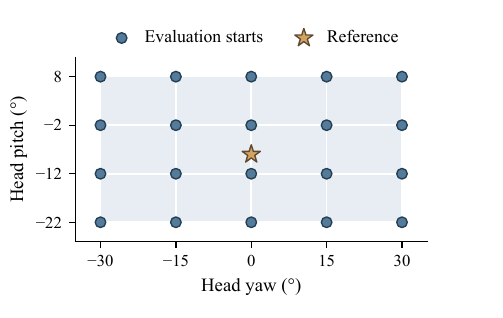}
\caption{\textbf{Physical-robot head-view perturbations.} Twenty equally weighted starting targets form a $5\times4$ yaw--pitch grid within the head-search domain. The star marks the reference head pose $(0^\circ,-8^\circ)$, which is separate from the 20 perturbed starts. Stay and UGVS share the same starting targets for each task.}
\label{fig:real_head_protocol}
\end{figure}

\noindent\textbf{Paired evaluation.} Figure~\ref{fig:real_head_protocol} shows the 20 equally weighted targets, given by the Cartesian product of yaw $\{-30,-15,0,15,30\}^\circ$ and pitch $\{-22,-12,-2,8\}^\circ$.

The operator resets objects and arms between runs, assigns the same execution seed to both methods and labels success. Table~\ref{tab:robot_pairs} gives the paired outcomes behind Table~\ref{tab:real}. The original ten trials per task are separate from these pairs.

\begin{table}[H]
\centering\small
\caption{\textbf{Outcomes on the same physical starts.} Each row partitions 20 pairs. The middle columns count cases where only one method succeeds.}
\label{tab:robot_pairs}
\begin{tabular*}{\linewidth}{@{\extracolsep{\fill}}lrrrr@{}}
\toprule
Task & Both & Stay only & UGVS only & Neither\\
\midrule
Scan & 1 & 1 & 4 & 14\\
Handover & 2 & 0 & 5 & 13\\
Stack bowls & 3 & 2 & 4 & 11\\
Place near pot & 5 & 2 & 4 & 9\\
\midrule
Total & 11 & 5 & 17 & 47\\
\bottomrule
\end{tabular*}
\end{table}

\noindent\textbf{Transfer beyond handover.} Excluding the task used to train the searcher leaves 60 pairs across three tasks. The same frozen $\pi_{0.5}$ succeeds in 14 of these trials from the initial view and 21 after search. All three tasks contribute four rescues each. The difference in net gains comes from one new failure in scanning and two each in stacking and placement.

\noindent\textbf{From head motion to execution.} Figure~\ref{fig:real_demo_cases} follows four recovery examples, including the handover in Fig.~\ref{fig:recovery_cases}. We recorded these pairs separately for illustration and excluded them from the success counts. Each shares the layout, starting head pose and execution seed. In stacking, both runs lift a bowl. The stack tips during fixed-view placement, while after search the gripper releases the nested bowls and withdraws.
\section{Limitations and Future Work}
\label{app:limitations}
\textbf{Active perception during execution.} UGVS searches before the first manipulation action and then holds the head pose fixed. If the arm later occludes the target or an object slips during a grasp, the searcher cannot acquire a new view to guide recovery. A controller that interleaves sensing and manipulation would need to decide when to pause, what to sense, and how to resume the task. For example, a new head view could reveal an occluded target, while tactile feedback could help determine whether the object is still in the gripper.

\noindent\textbf{Feedback beyond flow matching.} UGVS scores a view from changes in denoising velocity along a flow-matching trajectory. Policies with other action generators, such as autoregressive action decoders, lack this trajectory and cannot supply Accel directly. Extending the search to these policies requires an uncertainty signal suited to the action generator. Future work should test whether the signal ranks views by manipulation success within a given scene and whether a searcher trained with it improves closed-loop success at a fixed query budget.

{\small\begin{thebibliography}{48}
\providecommand{\natexlab}[1]{#1}
\providecommand{\url}[1]{\texttt{#1}}
\expandafter\ifx\csname urlstyle\endcsname\relax
  \providecommand{\doi}[1]{doi: #1}\else
  \providecommand{\doi}{doi: \begingroup \urlstyle{rm}\Url}\fi

\bibitem[Aloimonos et~al.(1988)Aloimonos, Weiss, and
  Bandyopadhyay]{aloimonos1988}
John Aloimonos, Isaac Weiss, and Amit Bandyopadhyay.
\newblock Active vision.
\newblock \emph{International Journal of Computer Vision}, 1\penalty0
  (4):\penalty0 333--356, 1988.

\bibitem[Bajcsy(1988)]{bajcsy1988}
Ruzena Bajcsy.
\newblock Active perception.
\newblock \emph{Proceedings of the IEEE}, 76\penalty0 (8):\penalty0 996--1005,
  1988.

\bibitem[Bajcsy et~al.(2018)Bajcsy, Aloimonos, and Tsotsos]{active2018}
Ruzena Bajcsy, Yiannis Aloimonos, and John~K. Tsotsos.
\newblock Revisiting active perception.
\newblock \emph{Autonomous Robots}, 42\penalty0 (2):\penalty0 177--196, 2018.

\bibitem[Bjorck et~al.(2025)Bjorck, Blukis, Casta{\~n}eda, Cherniadev, Da,
  Ding, et~al.]{groot15}
Johan Bjorck, Valts Blukis, Fernando Casta{\~n}eda, Nikita Cherniadev, Xingye
  Da, Runyu Ding, et~al.
\newblock {GR00T N1.5}: An improved open foundation model for generalist
  humanoid robots.
\newblock NVIDIA Research technical report, 2025.
\newblock June 11, 2025.

\bibitem[Black et~al.(2025)Black, Brown, Darpinian, Dhabalia, Driess, Esmail,
  et~al.]{pi05}
Kevin Black, Noah Brown, James Darpinian, Karan Dhabalia, Danny Driess, Adnan
  Esmail, et~al.
\newblock $\pi_{0.5}$: a vision-language-action model with open-world
  generalization.
\newblock In \emph{Proceedings of The 9th Conference on Robot Learning}, pages
  17--40, 2025.

\bibitem[Chaumette and Hutchinson(2006)]{visualservo}
Fran{\c c}ois Chaumette and Seth Hutchinson.
\newblock Visual servo control, part {I}: Basic approaches.
\newblock \emph{IEEE Robotics \& Automation Magazine}, 13\penalty0
  (4):\penalty0 82--90, 2006.

\bibitem[Chi et~al.(2025)Chi, Xu, Feng, Cousineau, Du, Burchfiel, Tedrake, and
  Song]{diffusionpolicy}
Cheng Chi, Zhenjia Xu, Siyuan Feng, Eric Cousineau, Yilun Du, Benjamin
  Burchfiel, Russ Tedrake, and Shuran Song.
\newblock Diffusion policy: Visuomotor policy learning via action diffusion.
\newblock \emph{The International Journal of Robotics Research}, 44\penalty0
  (10--11):\penalty0 1684--1704, 2025.

\bibitem[Denzler and Brown(2002)]{activeinfo}
Joachim Denzler and Christopher~M. Brown.
\newblock Information theoretic sensor data selection for active object
  recognition and state estimation.
\newblock \emph{IEEE Transactions on Pattern Analysis and Machine
  Intelligence}, 24\penalty0 (2):\penalty0 145--157, 2002.

\bibitem[Driess et~al.(2023)Driess, Xia, Sajjadi, Lynch, Chowdhery, Ichter,
  Wahid, Tompson, Vuong, Yu, Huang, Chebotar, Sermanet, Duckworth, Levine,
  Vanhoucke, Hausman, Toussaint, Greff, Zeng, Mordatch, and Florence]{palme}
Danny Driess, Fei Xia, Mehdi S.~M. Sajjadi, Corey Lynch, Aakanksha Chowdhery,
  Brian Ichter, Ayzaan Wahid, Jonathan Tompson, Quan Vuong, Tianhe Yu, Wenlong
  Huang, Yevgen Chebotar, Pierre Sermanet, Daniel Duckworth, Sergey Levine,
  Vincent Vanhoucke, Karol Hausman, Marc Toussaint, Klaus Greff, Andy Zeng,
  Igor Mordatch, and Pete Florence.
\newblock {PaLM-E}: An embodied multimodal language model.
\newblock In \emph{Proceedings of the 40th International Conference on Machine
  Learning}, pages 8469--8488, 2023.

\bibitem[Fei et~al.(2026)Fei, Wang, Shi, Dai, Cai, Qian, Ji, He, Zhang, Fei,
  Fu, Gong, and Qiu]{liberoplus}
Senyu Fei, Siyin Wang, Junhao Shi, Zihao Dai, Jikun Cai, Pengfang Qian, Li Ji,
  Xinzhe He, Shiduo Zhang, Zhaoye Fei, Jinlan Fu, Jingjing Gong, and Xipeng
  Qiu.
\newblock {LIBERO-Plus}: A progressive robustness benchmark for
  visual-language-action models.
\newblock In \emph{Proceedings of the IEEE/CVF Conference on Computer Vision
  and Pattern Recognition (CVPR)}, pages 38574--38583, 2026.

\bibitem[Gal and Ghahramani(2016)]{mcdropout}
Yarin Gal and Zoubin Ghahramani.
\newblock Dropout as a {Bayesian} approximation: Representing model uncertainty
  in deep learning.
\newblock In \emph{Proceedings of the 33rd International Conference on Machine
  Learning}, pages 1050--1059, 2016.

\bibitem[Geng et~al.(2026)Geng, Liu, Wu, Gu, and Fu]{activealign}
Jiawei Geng, Zhenyang Liu, Yuzheng Wu, Yongchong Gu, and Yanwei Fu.
\newblock Look before you act: Bridging active perception and
  vision-language-action models via observation-aligned data adaptation.
\newblock \emph{arXiv preprint arXiv:2610.23378}, 2026.

\bibitem[Goyal et~al.(2023)Goyal, Xu, Guo, Blukis, Chao, and Fox]{rvt}
Ankit Goyal, Jie Xu, Yijie Guo, Valts Blukis, Yu-Wei Chao, and Dieter Fox.
\newblock {RVT}: Robotic view transformer for {3D} object manipulation.
\newblock In \emph{Proceedings of The 7th Conference on Robot Learning}, pages
  694--710, 2023.

\bibitem[Heo et~al.(2026)Heo, Woo, Kim, Kim, Lee, Lee, and Kim]{anycamvla}
Hyeongjun Heo, Seungyeon Woo, Sang~Min Kim, Junho Kim, Junho Lee, Yonghyeon
  Lee, and Young~Min Kim.
\newblock {AnyCamVLA}: Zero-shot camera adaptation for viewpoint robust
  vision-language-action models.
\newblock In \emph{IEEE/RSJ International Conference on Intelligent Robots and
  Systems (IROS)}, 2026.

\bibitem[Huang et~al.(2026)Huang, Wei, Wang, Cai, and Wang]{crossviewflow}
Bingqi Huang, Bingchuan Wei, Xuan Wang, Yingkai Cai, and Zhaokui Wang.
\newblock Cross-view action consistency for camera-robust
  vision-language-action policies.
\newblock \emph{arXiv preprint arXiv:2608.06965v2}, 2026.

\bibitem[Huang et~al.(2023)Huang, Wang, Zhang, Li, Wu, and Fei-Fei]{voxposer}
Wenlong Huang, Chen Wang, Ruohan Zhang, Yunzhu Li, Jiajun Wu, and Li Fei-Fei.
\newblock {VoxPoser}: Composable {3D} value maps for robotic manipulation with
  language models.
\newblock In \emph{Proceedings of The 7th Conference on Robot Learning}, pages
  540--562, 2023.

\bibitem[Ichter et~al.(2023)Ichter, Brohan, Chebotar, Finn, Hausman, Herzog,
  et~al.]{saycan}
Brian Ichter, Anthony Brohan, Yevgen Chebotar, Chelsea Finn, Karol Hausman,
  Alexander Herzog, et~al.
\newblock Do as {I} can, not as {I} say: Grounding language in robotic
  affordances.
\newblock In \emph{Proceedings of The 6th Conference on Robot Learning}, pages
  287--318, 2023.

\bibitem[Jayaraman and Grauman(2016)]{jayaraman2016}
Dinesh Jayaraman and Kristen Grauman.
\newblock Look-ahead before you leap: End-to-end active recognition by
  forecasting the effect of motion.
\newblock In \emph{European Conference on Computer Vision (ECCV)}, pages
  489--505, 2016.

\bibitem[Jayaraman and Grauman(2018)]{jayaraman2018}
Dinesh Jayaraman and Kristen Grauman.
\newblock Learning to look around: Intelligently exploring unseen environments
  for unknown tasks.
\newblock In \emph{Proceedings of the IEEE Conference on Computer Vision and
  Pattern Recognition (CVPR)}, pages 1238--1247, 2018.

\bibitem[Kendall and Gal(2017)]{uncertaintytypes}
Alex Kendall and Yarin Gal.
\newblock What uncertainties do we need in {Bayesian} deep learning for
  computer vision?
\newblock In \emph{Advances in Neural Information Processing Systems}, pages
  5574--5584, 2017.

\bibitem[Kim et~al.(2026)Kim, Jang, Koo, Jang, Kim, et~al.]{rldx1}
Dongyoung Kim, Huiwon Jang, Myungkyu Koo, Suhyeok Jang, Taeyoung Kim, et~al.
\newblock {RLDX-1} technical report.
\newblock \emph{arXiv preprint arXiv:2605.03269}, 2026.

\bibitem[Kim et~al.(2025)Kim, Pertsch, Karamcheti, Xiao, Balakrishna, Nair,
  Rafailov, Foster, Sanketi, Vuong, Kollar, Burchfiel, Tedrake, Sadigh, Levine,
  Liang, and Finn]{openvla}
Moo~Jin Kim, Karl Pertsch, Siddharth Karamcheti, Ted Xiao, Ashwin Balakrishna,
  Suraj Nair, Rafael Rafailov, Ethan~P Foster, Pannag~R Sanketi, Quan Vuong,
  Thomas Kollar, Benjamin Burchfiel, Russ Tedrake, Dorsa Sadigh, Sergey Levine,
  Percy Liang, and Chelsea Finn.
\newblock {OpenVLA}: An open-source vision-language-action model.
\newblock In \emph{Proceedings of The 8th Conference on Robot Learning}, pages
  2679--2713, 2025.

\bibitem[Lakshminarayanan et~al.(2017)Lakshminarayanan, Pritzel, and
  Blundell]{ensembles}
Balaji Lakshminarayanan, Alexander Pritzel, and Charles Blundell.
\newblock Simple and scalable predictive uncertainty estimation using deep
  ensembles.
\newblock In \emph{Advances in Neural Information Processing Systems}, pages
  6402--6413, 2017.

\bibitem[Lee et~al.(2025)Lee, Kang, and Kuo]{diffdagger}
Sung-Wook Lee, Xuhui Kang, and Yen-Ling Kuo.
\newblock {Diff-DAgger}: Uncertainty estimation with diffusion policy for
  robotic manipulation.
\newblock In \emph{IEEE International Conference on Robotics and Automation
  (ICRA)}, pages 4845--4852, 2025.

\bibitem[Li et~al.(2026{\natexlab{a}})Li, Li, Fu, Liu, Liu, Yang, and
  King]{clipdomainsurvey}
Jindong Li, Yongguang Li, Yali Fu, Jiahong Liu, Yixin Liu, Menglin Yang, and
  Irwin King.
\newblock {CLIP}-powered domain generalization and domain adaptation: A
  comprehensive survey.
\newblock \emph{IEEE Transactions on Pattern Analysis and Machine
  Intelligence}, 48\penalty0 (5):\penalty0 5405--5424, 2026{\natexlab{a}}.

\bibitem[Li et~al.(2026{\natexlab{b}})Li, Guo, Zhang, Cai, He, Guo, and
  Xiong]{soma}
Pengteng Li, Weiyu Guo, He Zhang, Tiefu Cai, Xiao He, Yandong Guo, and Hui
  Xiong.
\newblock Spatial memory for out-of-vision manipulation in
  vision-language-action.
\newblock In \emph{Proceedings of the 43rd International Conference on Machine
  Learning}, pages 67119--67142, 2026{\natexlab{b}}.

\bibitem[Li et~al.(2026{\natexlab{c}})Li, Li, Wang, Xing, Niu, Wang, and
  Yang]{openxpert}
Yongguang Li, Jindong Li, Qi Wang, QianLi Xing, Runliang Niu, Shengsheng Wang,
  and Menglin Yang.
\newblock Beyond retraining: Training-free unknown class filtering for
  source-free open set domain adaptation of vision--language models.
\newblock In \emph{Proceedings of the AAAI Conference on Artificial
  Intelligence}, pages 23265--23273, 2026{\natexlab{c}}.

\bibitem[Li et~al.(2026{\natexlab{d}})Li, Mao, Lan, Rong, Hu, Zhang,
  et~al.]{fluxvla}
Yinhao Li, Weixin Mao, Zihan Lan, Jikun Rong, Qirui Hu, Yiming Zhang, et~al.
\newblock {FluxVLA} engine: A one-stop {VLA} engineering platform for embodied
  intelligence.
\newblock \emph{arXiv preprint arXiv:2609.17210v2}, 2026{\natexlab{d}}.

\bibitem[{LimX Dynamics}(2026)]{fluxweights}
{LimX Dynamics}.
\newblock {FluxVLA Engine}: Released checkpoints and benchmark results.
\newblock Official model release, 2026.

\bibitem[Lipman et~al.(2023)Lipman, Chen, Ben-Hamu, Nickel, and
  Le]{flowmatching}
Yaron Lipman, Ricky T.~Q. Chen, Heli Ben-Hamu, Maximilian Nickel, and Matt Le.
\newblock Flow matching for generative modeling.
\newblock In \emph{International Conference on Learning Representations
  (ICLR)}, 2023.

\bibitem[Liu et~al.(2023)Liu, Zhu, Gao, Feng, Liu, Zhu, and Stone]{libero}
Bo Liu, Yifeng Zhu, Chongkai Gao, Yihao Feng, Qiang Liu, Yuke Zhu, and Peter
  Stone.
\newblock {LIBERO}: Benchmarking knowledge transfer for lifelong robot
  learning.
\newblock In \emph{Advances in Neural Information Processing Systems}, pages
  44776--44791, 2023.

\bibitem[Liu et~al.(2026{\natexlab{a}})Liu, Zhou, Chi, Han, Rong, Chen, Wang,
  Wang, and Zhang]{sapave}
Mengzhen Liu, Enshen Zhou, Cheng Chi, Yi Han, Shanyu Rong, Liming Chen, Pengwei
  Wang, Zhongyuan Wang, and Shanghang Zhang.
\newblock {SaPaVe}: Towards active perception and manipulation in
  vision-language action models for robotics.
\newblock In \emph{Proceedings of the IEEE/CVF Conference on Computer Vision
  and Pattern Recognition (CVPR)}, pages 37164--37174, 2026{\natexlab{a}}.

\bibitem[Liu et~al.(2026{\natexlab{b}})Liu, Gu, Wang, Xue, and Fu]{activevla}
Zhenyang Liu, Yongchong Gu, Yikai Wang, Xiangyang Xue, and Yanwei Fu.
\newblock {ActiveVLA}: Injecting active perception into vision-language-action
  models for precise {3D} robotic manipulation.
\newblock In \emph{Proceedings of the IEEE/CVF Conference on Computer Vision
  and Pattern Recognition (CVPR)}, pages 8141--8151, 2026{\natexlab{b}}.

\bibitem[Mnih et~al.(2014)Mnih, Heess, Graves, and Kavukcuoglu]{mnih2014}
Volodymyr Mnih, Nicolas Heess, Alex Graves, and Koray Kavukcuoglu.
\newblock Recurrent models of visual attention.
\newblock In \emph{Advances in Neural Information Processing Systems}, pages
  2204--2212, 2014.

\bibitem[Morrison et~al.(2019)Morrison, Corke, and Leitner]{mvp}
Douglas Morrison, Peter Corke, and J{\"u}rgen Leitner.
\newblock Multi-view picking: Next-best-view reaching for improved grasping in
  clutter.
\newblock In \emph{IEEE International Conference on Robotics and Automation
  (ICRA)}, pages 8762--8768, 2019.

\bibitem[Nasiriany et~al.(2024)Nasiriany, Maddukuri, Zhang, Parikh, Lo, Joshi,
  Mandlekar, and Zhu]{robocasa}
Soroush Nasiriany, Abhiram Maddukuri, Lance Zhang, Adeet Parikh, Aaron Lo,
  Abhishek Joshi, Ajay Mandlekar, and Yuke Zhu.
\newblock {RoboCasa}: Large-scale simulation of household tasks for generalist
  robots.
\newblock In \emph{Robotics: Science and Systems (RSS)}, 2024.

\bibitem[{NVIDIA} et~al.(2025){NVIDIA}, Bjorck, Casta{\~n}eda, Cherniadev, Da,
  Ding, et~al.]{grootn1}
{NVIDIA}, Johan Bjorck, Fernando Casta{\~n}eda, Nikita Cherniadev, Xingye Da,
  Runyu Ding, et~al.
\newblock {GR00T N1}: An open foundation model for generalist humanoid robots.
\newblock \emph{arXiv preprint arXiv:2503.14734}, 2025.

\bibitem[{NVIDIA GEAR}(2025)]{gr1tasks}
{NVIDIA GEAR}.
\newblock {RoboCasa GR-1 Tabletop Tasks}.
\newblock Official simulation environment release, 2025.

\bibitem[{Physical Intelligence}(2026)]{openpilibero}
{Physical Intelligence}.
\newblock {OpenPI}: {LIBERO} evaluation and released checkpoint results.
\newblock Official software documentation, 2026.

\bibitem[Rao et~al.(2026)Rao, Zhao, Guo, Fei, Guo, and Xiong]{rao2026accel}
Ziyang Rao, Yiren Zhao, Weiyu Guo, Ben Fei, Yandong Guo, and Hui Xiong.
\newblock The geometry of flow-matching uncertainty: A cost-free uncertainty
  proxy and its application in flow-based {VLA} failure detection.
\newblock \emph{arXiv preprint arXiv:2607.27933v3}, 2026.

\bibitem[Schneider et~al.(2026)Schneider, de~Farias, Calandra, Chen, and
  Peters]{apple}
Tim Schneider, Cristiana de Farias, Roberto Calandra, Liming Chen, and Jan
  Peters.
\newblock {APPLE}: Toward general active perception via reinforcement learning.
\newblock In \emph{International Conference on Learning Representations
  (ICLR)}, pages 97598--97624, 2026.

\bibitem[Schulman et~al.(2016)Schulman, Moritz, Levine, Jordan, and
  Abbeel]{gae}
John Schulman, Philipp Moritz, Sergey Levine, Michael~I. Jordan, and Pieter
  Abbeel.
\newblock High-dimensional continuous control using generalized advantage
  estimation.
\newblock In \emph{International Conference on Learning Representations
  (ICLR)}, 2016.

\bibitem[Schulman et~al.(2017)Schulman, Wolski, Dhariwal, Radford, and
  Klimov]{ppo}
John Schulman, Filip Wolski, Prafulla Dhariwal, Alec Radford, and Oleg Klimov.
\newblock Proximal policy optimization algorithms.
\newblock \emph{arXiv preprint arXiv:1707.06347}, 2017.

\bibitem[Tang et~al.(2026)Tang, Cai, Wang, and Wang]{sea2}
Tianci Tang, Tielong Cai, Hongwei Wang, and Gaoang Wang.
\newblock See, act, adapt: Active perception for unsupervised cross-domain
  visual adaptation via personalized {VLM}-guided agent.
\newblock In \emph{Proceedings of the 43rd International Conference on Machine
  Learning}, pages 118691--118708, 2026.

\bibitem[Vasudevan et~al.(2026)Vasudevan, Sagar, and Senanayake]{vantage}
Sreevishakh Vasudevan, Som Sagar, and Ransalu Senanayake.
\newblock Viewpoint-agnostic manipulation policies with strategic vantage
  selection.
\newblock In \emph{IEEE International Conference on Robotics and Automation
  (ICRA)}, pages 9895--9902, 2026.

\bibitem[Vaswani et~al.(2017)Vaswani, Shazeer, Parmar, Uszkoreit, Jones, Gomez,
  Kaiser, and Polosukhin]{transformer}
Ashish Vaswani, Noam Shazeer, Niki Parmar, Jakob Uszkoreit, Llion Jones,
  Aidan~N. Gomez, {\L}ukasz Kaiser, and Illia Polosukhin.
\newblock Attention is all you need.
\newblock In \emph{Advances in Neural Information Processing Systems}, pages
  5998--6008, 2017.

\bibitem[Wang et~al.(2026)Wang, Saxena, Cheng, Koga, and Xu]{see2act}
Kuancheng Wang, Vaibhav Saxena, Shuo Cheng, Yotto Koga, and Danfei Xu.
\newblock Learning to see while learning to act: Diffusion models for active
  perception in robot imitation.
\newblock \emph{arXiv preprint arXiv:2606.23625v2}, 2026.

\bibitem[Zitkovich et~al.(2023)Zitkovich, Yu, Xu, Xu, Xiao, Xia, et~al.]{rt2}
Brianna Zitkovich, Tianhe Yu, Sichun Xu, Peng Xu, Ted Xiao, Fei Xia, et~al.
\newblock {RT-2}: Vision-language-action models transfer web knowledge to
  robotic control.
\newblock In \emph{Proceedings of The 7th Conference on Robot Learning}, pages
  2165--2183, 2023.

\end{thebibliography}}
\end{document}